# Development and Field Evaluation of a Single-Antenna RTK-GNSS Navigation System for an Over-the-Row UGV in Cotton Fields

Asifur Rahman[a*], Hussein Gharakhani[a,] John Wes Lowe[a], Jingdao Chen[b], Brian K. Pieralisi[c], Md Sazedur Rahman[a], Conner Wright[a]

[a] Department of Agricultural and Biological Engineering, Mississippi State University, Mississippi State, MS 39762, USA

[b] Department of Computer Science & Engineering, Mississippi State University, Mississippi State, MS 39762, USA

[c] Department of Plant and Soil Sciences, Mississippi State University, Mississippi State, MS 39762, USA

[*] Corresponding author: ar2935@msstate.edu

## Abstract

Preharvest plastic contamination in cotton fields creates a need for autonomous ground vehicles capable of navigating crop rows and supporting robotic retrieval. This study developed and field-evaluated a single-antenna real-time kinematic global navigation satellite system (RTK-GNSS) navigation framework for a modified over-the-row unmanned ground vehicle (UGV). A controller combining cross-track error (XTE), the lateral deviation from the reference path, with proportional-derivative (PD) feedback, low-pass filtering (LPF), trajectory-derived heading feedback, steering constraints, and an adaptive-speed approach to predefined target positions (waypoints) was implemented. Straight-line guidance was evaluated on nominal 111 m reference paths at commanded speeds of 0.50, 0.75, and 1.00 m/s at Site A (gravel road) and Site B (cotton field). Waypoint navigation was evaluated at 4, 8, and 16 m spacing. The median absolute unfiltered (raw) XTE was 1.2 cm at Site A and 1.1 cm at Site B, with corresponding 95th-percentile errors of 5.5 and 3.5 cm, respectively. The mean radial waypoint acceptance distances, measured from the UGV position when the target was accepted to the commanded waypoint, were 13.8 cm at Site A and 13.5 cm at Site B, consistent with the predefined 15 cm arrival radius. The results demonstrate centimeter-scale RTK-GNSS-referenced lateral tracking and consistent target acceptance under the tested field conditions, providing a navigation foundation for subsequent integration with robotic plastic contaminant retrieval.

Keywords: Agricultural robotics, RTK-GNSS, path tracking, cross-track error, waypoint navigation, cotton contamination

# 1. Introduction

## 1.1 Plastic contamination in agricultural fields

The United States is a major cotton exporter, and United States Department of Agriculture (USDA) market projections highlight the importance of its participation in global cotton trade (Meyer & Dew, 2026). Cotton production depends on maintaining fiber quality through harvesting, ginning, and textile processing. Plastic contaminants, including bags, mulch films, and packaging materials, may become mixed with harvested seed cotton and fragment during processing, making removal difficult (Adeleke, 2023; Yadav et al., 2023). Preventing contamination before harvest can reduce the entry of plastic into the cotton processing stream. Recent research has examined plastic module-cover damage and the detection of plastic fragments concealed in cotton, emphasizing the value of prevention before harvesting and processing (Elliott et al., 2026; Iqbal et al., 2025).

Plastic debris may become entangled in cotton plants or remain on the soil surface before harvest (Adeleke, 2023; Yadav et al., 2023). In a field survey conducted for this project, 57 plastic contaminants were collected from three cotton fields near a highway in Brooksville, Mississippi. They included bags, bottles, cups and other debris, demonstrating variation in contaminant type and location within the crop environment (Figure 1).

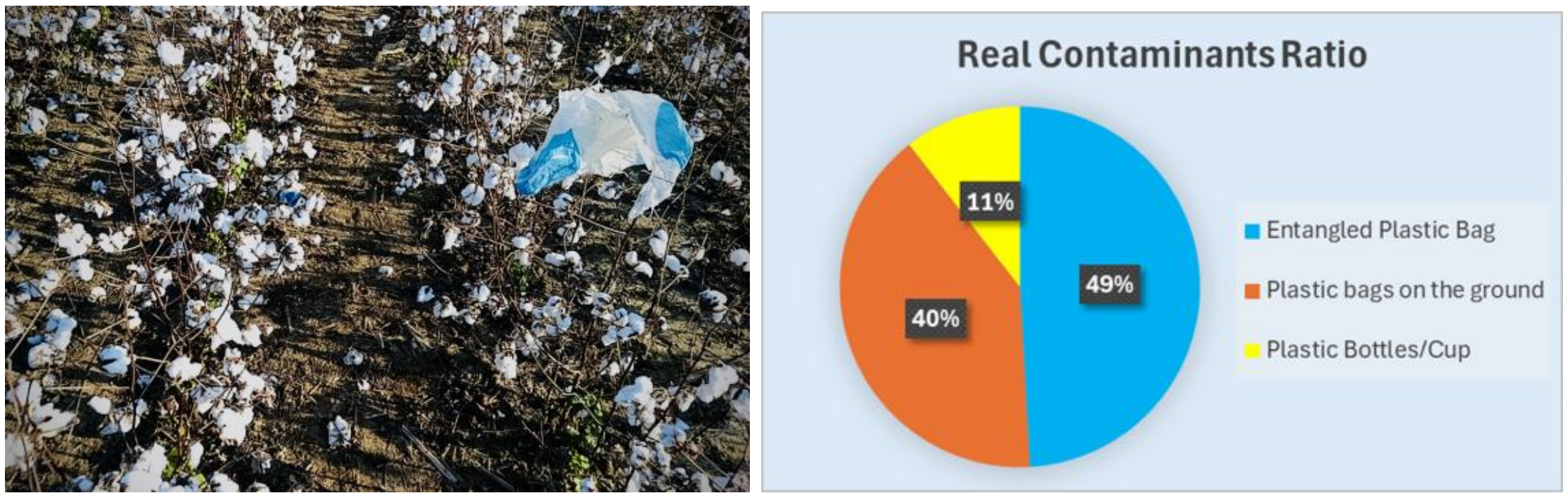

*Figure 1. Plastic contamination observed in cotton fields in Brooksville, Mississippi (left), and distribution of collected contaminants by type and location (right).*

As shown in Figure 1, plastic bags accounted for 89% of the contaminants collected, including bags entangled in cotton plants (49%) and bags on the ground (40%). Entangled bags are particularly susceptible to collection during harvest, while bags on the ground may also be picked up. Bottles and cups represented 11% of collected debris. Plastic fragments mixed with cotton during harvest can persist through ginning and subsequent textile processing (Figure 2), increasing cleaning and quality-control requirements and potentially reducing cotton value (Adeleke, 2023). Industry reports also document the costs of contaminated cotton for merchants and textile mills (Huguley, 2020).

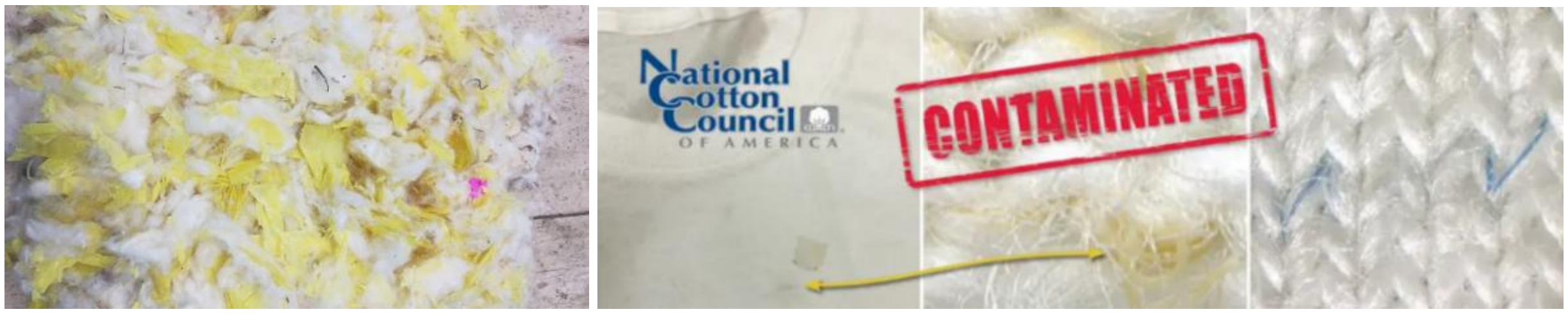

*Figure 2. Plastic contamination in cotton fiber. Torn plastic fragments become mixed with cotton lint and can fragment further during handling and processing (Council, 2015; Huguley, 2020).*

## 1.2 Current practices and potential solutions for plastic retrieval from cotton fields

Preharvest scouting and manual retrieval help reduce cotton contamination (Council, 2015). However, locating and collecting plastic bags by hand is labor-intensive, particularly when foliage obscures the debris (Yadav et al., 2023). A collaborative system combining an unmanned aerial vehicle (UAV) and an unmanned ground vehicle (UGV) offers a potential solution. The UAV can survey the field and locate contaminants, while the UGV can navigate to those locations for close-range detection and retrieval.

Several studies have investigated UAV-based detection of plastic contaminants in cotton fields. Hardin et al. (2018) used aerial visible and near-infrared imagery to assess the feasibility of locating field debris before harvest. Blake et al. (2023) evaluated aerial camera and lens combinations for contaminant imaging. Yadav et al. (2023) subsequently applied deep-learning object detection to aerial images of plastic bags entangled at different heights in cotton plants. These studies demonstrate the potential of UAV-based detection to direct collection efforts, while physical retrieval remains a separate task.

In contrast, ground-based robotic retrieval of plastic bags from cotton fields has received limited research attention. Barnes et al. (2021) identified robotic plastic retrieval as a potential application of automation in cotton production. To the best of our knowledge, at the outset of the present research effort, published studies had not reported the development and field evaluation of a dedicated over-the-row UGV navigation system specifically for preharvest plastic bag retrieval in cotton fields. Recent work includes a 2024 cooperative project by the USDA Agricultural Research Service (ARS) on robotic plastic removal (USDA-ARS (United States Department of Agriculture, 2024) and complementary research on perception and manipulation using a modified Amiga UGV (Rahman, 2026).

In agriculture more broadly, UAVs offer efficient field-scale observation, whereas UGVs support close-range sensing and physical interaction with crops. For example, vision-guided ground robots have been investigated for cotton harvesting (Gharakhani et al., 2024). Collaborative UAV-UGV systems have also been developed for insect-trap inspection (Berger et al., 2023), cooperative vineyard operations (Mammarella et al., 2020), and targeted orchard spraying (Chen et al., 2024). For plastic retrieval, the UGV must provide crop clearance, accommodate a robotic manipulator and accurately reach target locations identified by the UAV. This study develops and evaluates the UGV and its navigation subsystem as the ground component of the proposed collaborative system.

## 1.3 Satellite-based guidance and research gap

Agricultural path tracking commonly uses geometric guidance and feedback control to correct deviations from planned routes (Zhang et al., 2025). Cross-track error (XTE) directly quantifies the perpendicular lateral deviation from a reference path, a central measure for navigation between crop rows. Heading error denotes the angular difference between the reference path direction and the estimated UGV heading. Real-time kinematic (RTK) global navigation satellite system (GNSS) positioning, referred to as RTK-GNSS, uses correction information from a reference station to improve position estimates. For example, Emmi et al. (2024) implemented proportional-derivative (PD) feedback of lateral and angular errors for straight-path guidance of an RTK-GNSS-equipped skid-steer agricultural robot. RTK-GNSS guidance performance also depends on receiver configuration, corrections and observation conditions (Mahato et al., 2024, 2025). Earlier Global Positioning System (GPS)-guided tractor research used lateral and orientation errors to generate steering corrections (Gomez-Gil et al., 2011). Independent agricultural testing of low-cost ZED-F9P-based positioning devices has also demonstrated centimeter-scale dynamic RTK positioning and guidance performance (Nguyen & Cho, 2023).

The engineering challenge addressed here is the adaptation of a navigation framework to a modified over-the-row UGV designed for cotton-row clearance and manipulator accommodation using a single UGV-mounted GNSS antenna. The study characterizes the implemented system across travel speeds, operating environments, successive passes and approaches to predefined target positions (waypoints).

## 1.4 Objectives of this research

The overall aim was to develop and field-evaluate a navigation framework for a customized over-the-row UGV intended to support preharvest plastic contaminant removal. The specific objectives were:

1. To modify a commercially available UGV into an over-the-row platform suitable for navigating in cotton fields and to implement a single-antenna RTK-GNSS navigation framework based on XTE and heading-error feedback.
2. To evaluate the navigation framework using straight-line guidance procedures based on the American Society of Agricultural and Biological Engineers (ASABE) and International Organization for Standardization (ISO) standard ASABE/ISO 12188-2 and separate waypoint navigation tests at Site A (gravel road) and Site B (cotton field).

The engineering contribution is the integration of a customized UGV with a single-antenna RTK-GNSS navigation architecture and the quantitative field characterization of its lateral tracking, signal conditioning, heading feedback and waypoint acceptance.

# 2. Materials and Methods

The UGV forms part of a proposed cooperative aerial and ground robotic system. In the proposed workflow, UAV imagery provides approximate contaminant coordinates, a UGV navigates toward them, and close-range perception and manipulation enable retrieval. Figure 3 illustrates the overall concept. The current experiments evaluate only the modified ground platform, its navigation framework, and associated field performance.

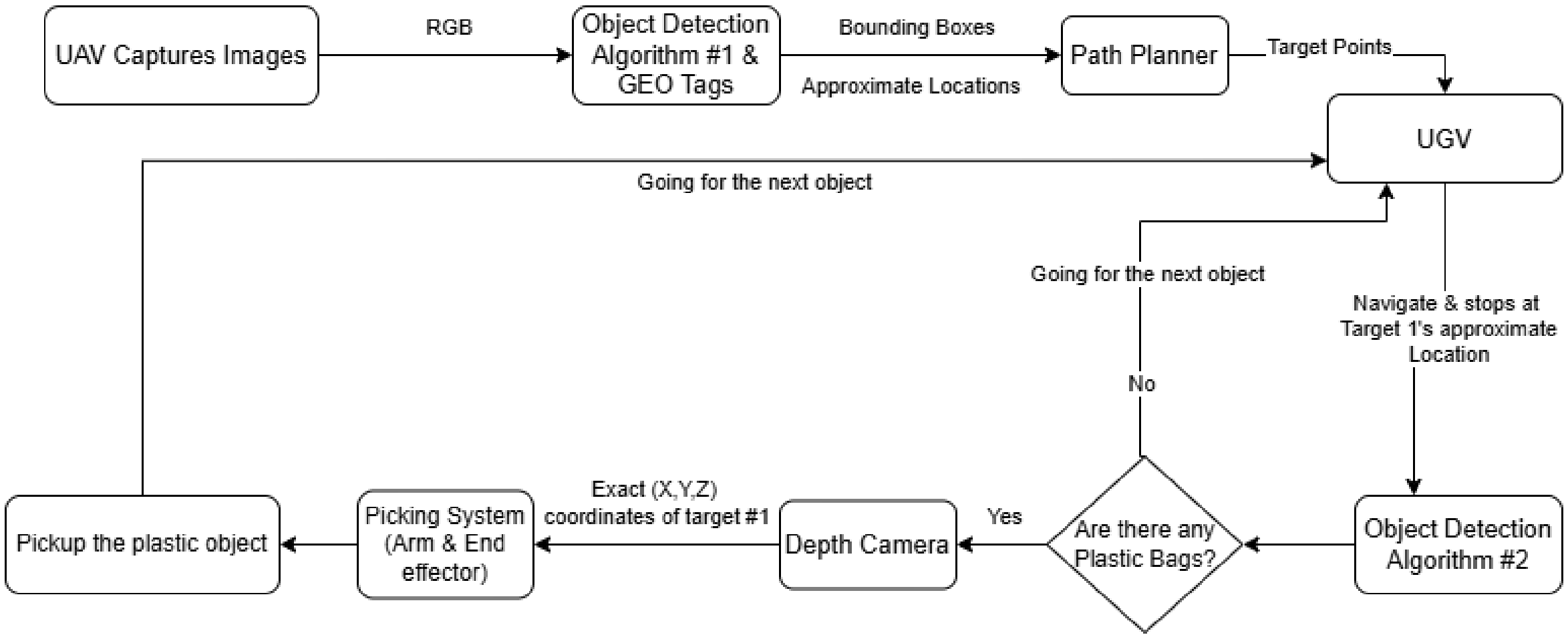

*Figure 3. Proposed cooperative UAV and UGV concept for plastic contaminant retrieval. The present study evaluates the UGV and its navigation subsystem.*

## 2.1 UGV platform and hardware

### 2.1.1 Modified Amiga UGV

A commercial Farm-ng Amiga UGV was selected as the base platform because of its modular chassis and electric drivetrain. The chassis was modified for operation over cotton rows and to provide mounting space for sensing and manipulation equipment.

The modified over-the-row chassis provided an internal clearance height of 1.68 m (5.5 ft) and an internal width of 1.83 m (6.0 ft), intended to accommodate two cotton rows (Figure 4). The upper structure provides mounting space for a robotic manipulator. The intended arrangement allows the arm to retract toward the upper chassis during travel to reduce the risk of contact with cotton plants. Manipulator workspace, structural loads and crop-contact performance were not evaluated in this navigation study. The need to account for cotton row geometry and vehicle access is consistent with earlier cotton-field rover studies (Fue et al., 2020).

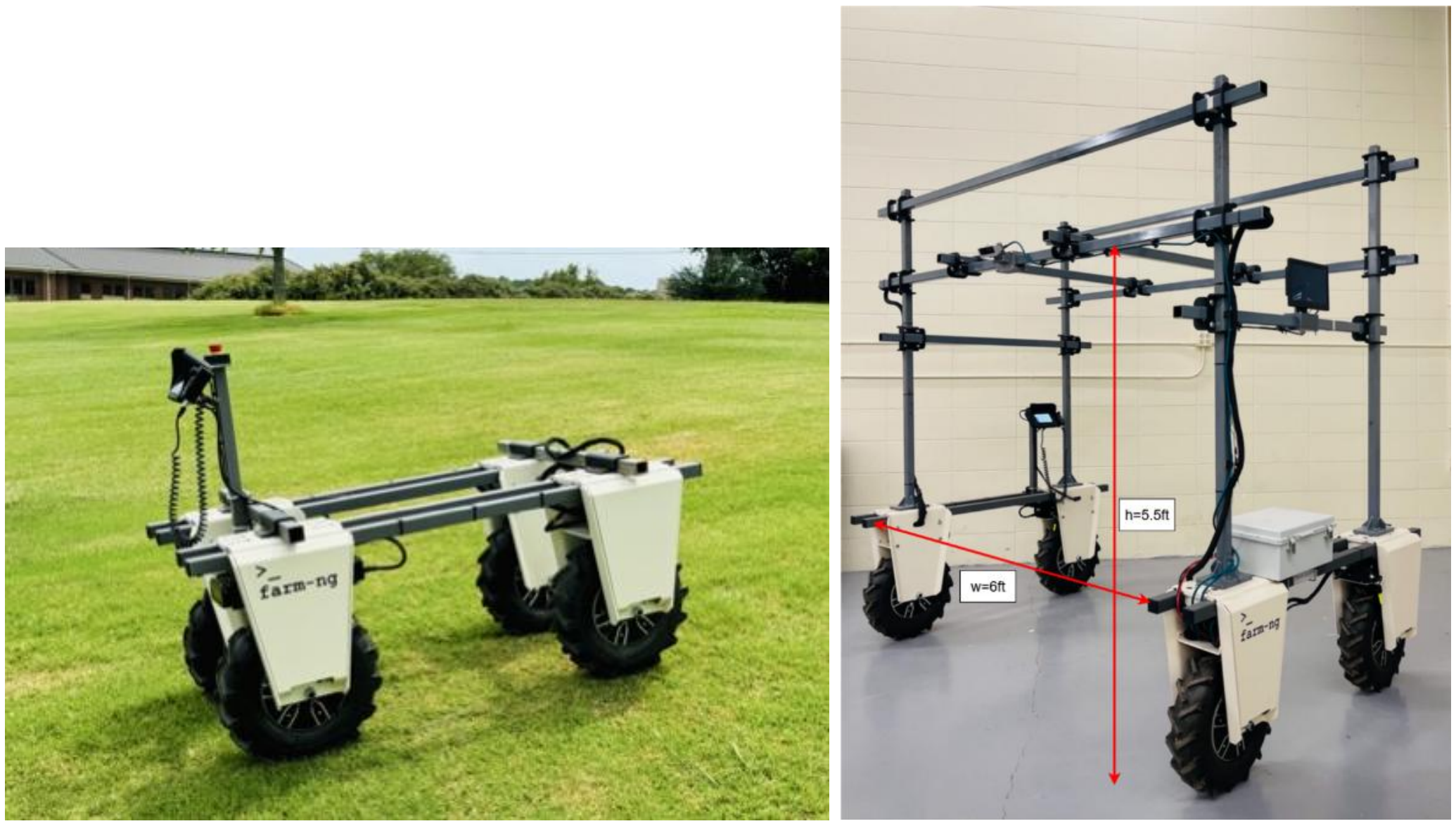

*Figure 4. Farm-ng Amiga UGV before modification (left) and modified over-the-row UGV with 1.68 m internal height and 1.83 m internal width (right).*

Due to the larger chassis size, the original power lines and communication lines were extended to match the new chassis configuration. The power cables were extended with Anderson connectors, and communication lines were extended with M8 and M12 connector cables. As shown in Figure 5, the platform included a GNSS antenna mounted above the chassis, a depth camera, a display, dual emergency stop buttons, a robotic arm, and dedicated system boxes for navigation control and robotic arm control.

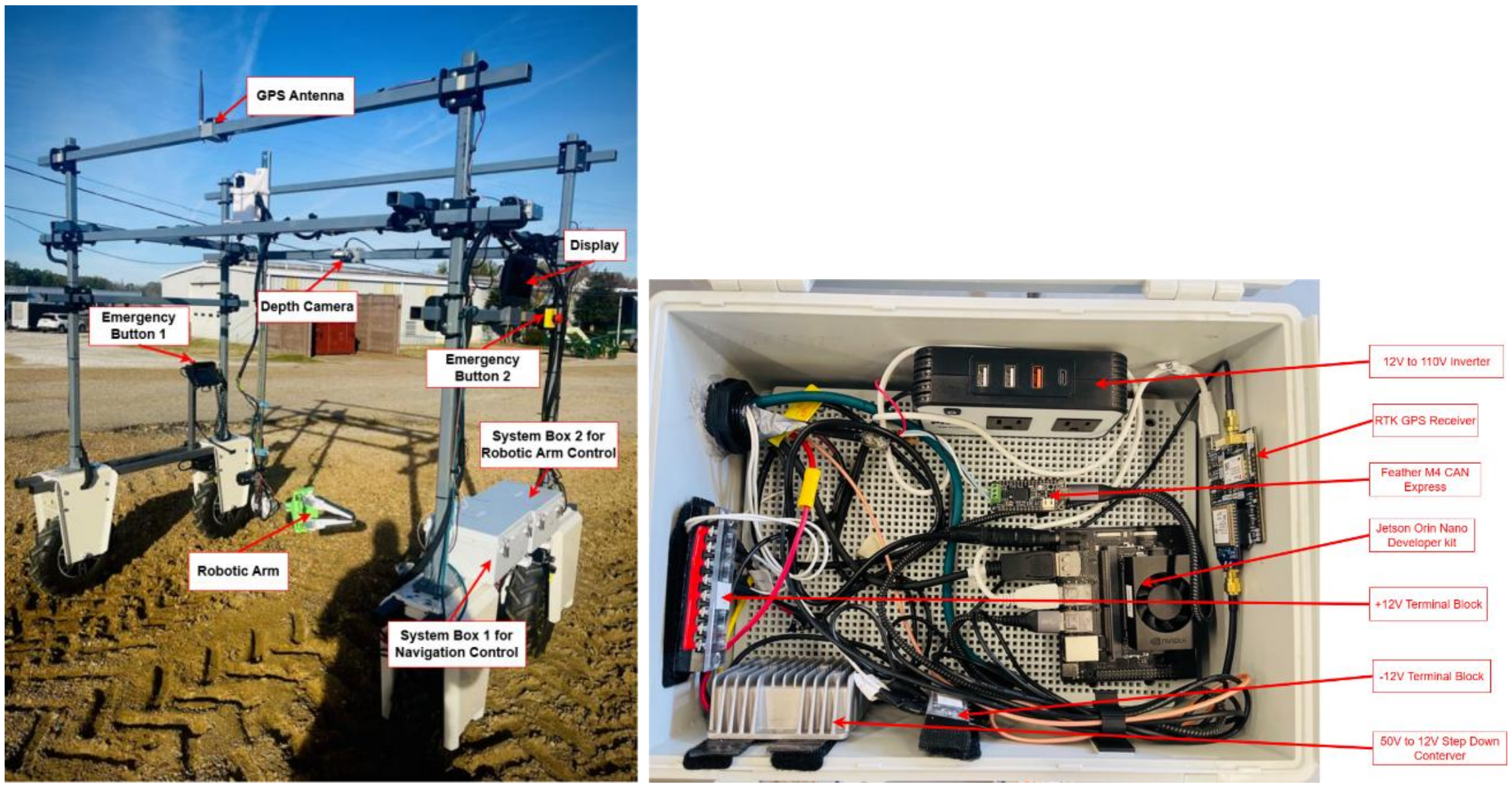

*Figure 5. Modified UGV with navigation and manipulation equipment (left) and internal layout of the navigation enclosure (right).*

### 2.1.2 Electronics, computing unit, and RTK-GNSS setup

The navigation hardware of the UGV was built around an NVIDIA Jetson Orin Nano Developer Kit (NVIDIA Corporation, CA, USA), which served as the main onboard computer. During each test, the Jetson received and processed RTK-GNSS data, executed the navigation algorithm, generated linear and angular motion commands, and recorded the test data for later analysis. The Jetson was selected because of its compact size, low power requirement, and sufficient computational capability for real-time navigation and future sensor integration.

To interface the onboard computer with the UGV drivetrain, an Adafruit Feather M4 CAN Express microcontroller (Adafruit Industries, NY, USA) was integrated into the system. The Feather M4 functioned as a communication bridge between the Jetson and the Amiga drivetrain by receiving motion commands from the Jetson through serial communication over Universal Serial Bus (USB) and transmitting them to the UGV through the Controller Area Network (CAN) bus. This arrangement enabled reliable low-level command delivery and responsive UGV control during field operation.

Positioning was provided by an ArduSimple simpleRTK2B Starter Kit LR (North American long-range radio version, ArduSimple, Spain), consisting of a stationary reference receiver and a rover receiver mounted on the UGV. Both receivers are based on the dual-frequency u-blox ZED-F9P chipset. The kit supports concurrent GPS (L1 C/A and L2C), GLONASS (Russian satellite navigation system, L1OF and L2OF), Galileo (E1 and E5b), and BeiDou (B1I and B2I) observations (ArduSimple, 2025a). One GNSS antenna was mounted above the UGV chassis (Figure 5), and the other served the stationary reference station. Separate radio antennas communicated the correction messages.

The reference station supplied differential carrier-phase correction information to the rover through the kit’s long-range radio link. The North American radio variant operates in configurable 902–907 and 915–927 MHz bands, with a manufacturer-rated maximum range of 10 km under unobstructed radio line-of-sight conditions. The kit supports Radio Technical Commission for Maritime Services (RTCM) base-to-rover correction messages (ArduSimple, 2025a, 2025b). The rover communicated position estimates to the Jetson through USB serial at 115,200 baud using National Marine Electronics Association (NMEA) GGA position-fix messages (GNGGA for combined GNSS or GPGGA for GPS). Position records were logged at approximately 5 Hz (4.97–5.02 records per second across the six tuning runs), as determined from the number of inter-record intervals and elapsed recording time.

The manufacturer specifies horizontal RTK positioning accuracy of 0.01 m + 1 part per million (ppm), expressed as circular error probable (CEP), and typical RTK convergence in less than 10 s under suitable observation conditions (u-blox, 2024). The baseline-dependent term corresponds to 1 mm per kilometer of base-to-rover separation. CEP is the radius within which 50% of horizontal position errors are expected to fall under the specified conditions. The receiver family supports RTK navigation output rates of up to 20 Hz, depending on configuration. Field studies of the ZED-F9P have shown that antenna selection and sky visibility influence positioning quality (Janos & Kuras, 2021).

The navigation enclosure also housed the RTK receiver and power conversion equipment. A display, keyboard and mouse supported operation and monitoring. Two emergency stop switches were connected to the Amiga safety circuit. Figure 6 summarizes the electronic, positioning and communication architecture.

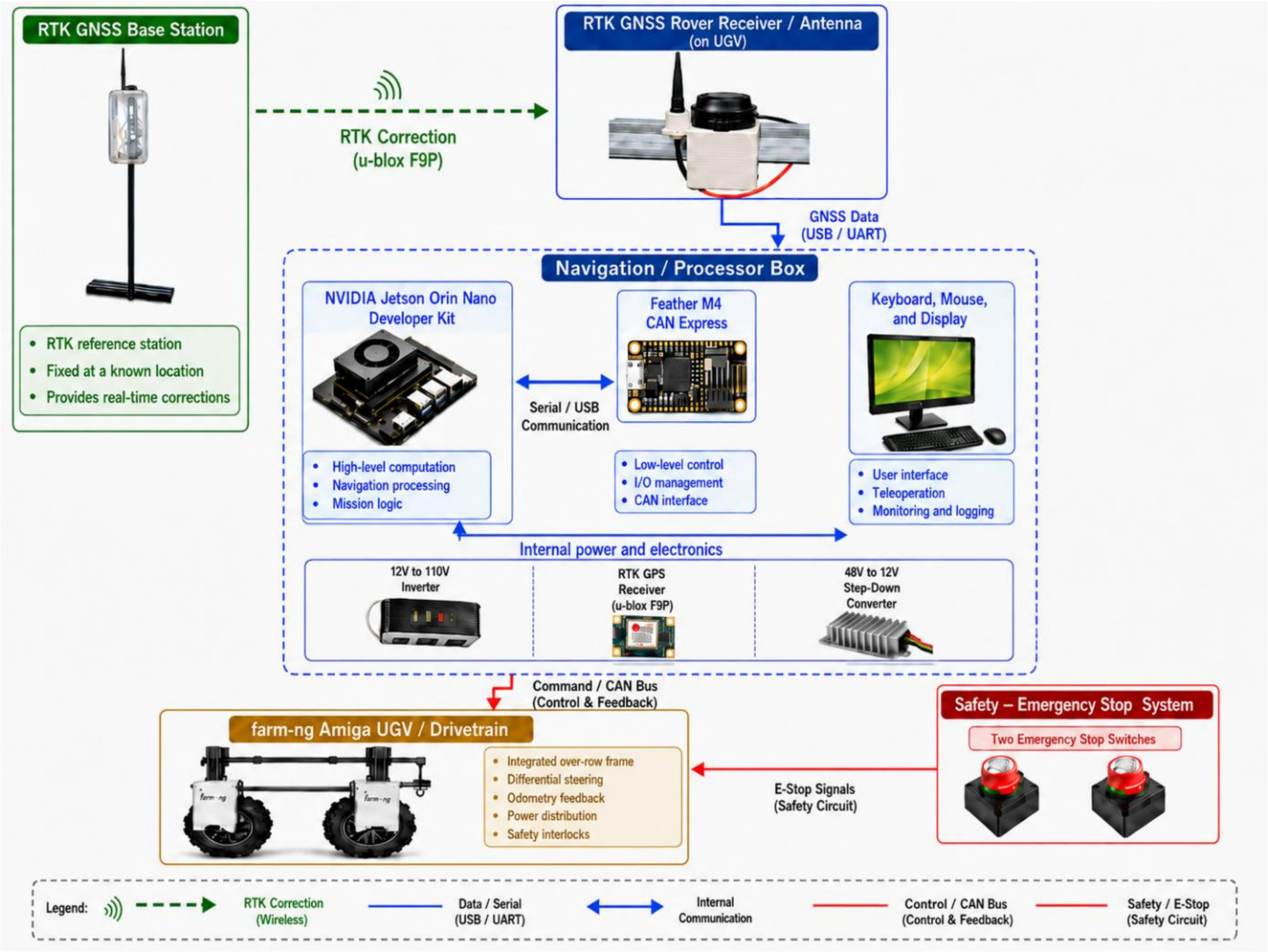

*Figure 6. Electronics, communication, safety, and RTK-GNSS architecture of the developed UGV navigation system.*

## 2.2 UGV kinematic representation

A skid-steer UGV turns by varying the drive speeds on its left and right sides. The motion of the modified skid-steer UGV was described using an ideal planar unicycle model (Figure 7a). The local Cartesian coordinates $x$ and $y$ denote the UGV position in meters, $\psi$ denotes the heading in radians, measured from the positive east axis toward the north, $v$ is the forward speed (m/s), and $\omega$ is the angular velocity (rad/s). An overdot denotes differentiation with respect to time. The ideal kinematic relationships are:

$$\dot{x} = v\cos\psi, \qquad \dot{y} = v\sin\psi, \qquad \dot{\psi} = \omega \tag{1}$$

For an ideal differential-drive approximation, $v_L$ and $v_R$ denote the effective left and right side speeds (m/s), and $W$ denotes the effective track width (m) (Figure 7a). These quantities are related to the commanded motion by:

$$v = \frac{v_R + v_L}{2}, \qquad \omega = \frac{v_R - v_L}{W} \tag{2}$$

Equations (1) and (2) describe the ideal motion of the UGV rather than calculations performed in the navigation software. The Jetson sends forward and angular velocity commands to the Feather M4, and the drivetrain executes the commands. The kinematic approximation neglects skid-steer slip and terrain-dependent deviations from ideal rolling motion (Mandow et al., 2007). The path-relative geometry and feedback structure in Figure 7b–d connect this representation to the implemented navigation method and its simplified local error analysis.

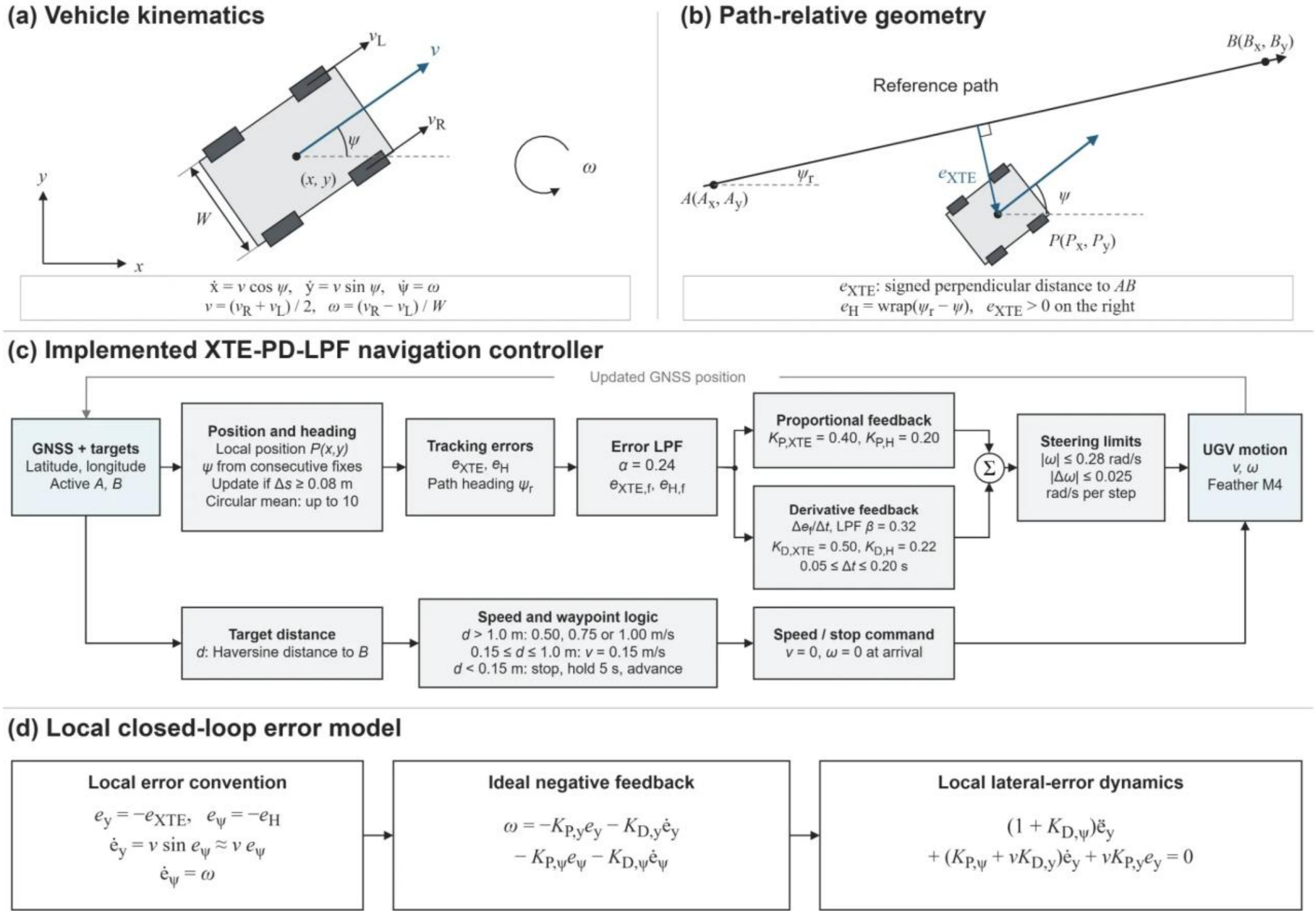

*Figure 7. Mathematical framework of the developed XTE-based navigation system: (a) UGV kinematic representation, (b) path-relative geometry and tracking errors, (c) implemented XTE-based PD navigation controller with low-pass filtering (LPF), and (d) idealized local closed-loop error model. Symbols and feedback parameters in panels (b–d) are defined in Sections 2.3.2–2.3.4.*

## 2.3 Navigation and control method

### 2.3.1 Navigation framework

Cross-track error (XTE) feedback was selected because the primary navigation task was to maintain a straight path between cotton rows while approaching predefined targets. Lateral-error and heading-error feedback has demonstrated effective guidance in GPS-guided tractors (Gomez-Gil et al., 2011) and RTK-GNSS-equipped agricultural robots (Emmi et al., 2024). For example, Emmi et al. (2024) reported an average absolute lateral error of approximately 7.6 cm for their lateral controller during farm tests. Direct XTE feedback is particularly suitable for the straight-row geometry because the perpendicular deviation can be calculated directly from the UGV position and the active reference segment. The selected controller combines this lateral feedback with motion-heading feedback to align the UGV with the reference path.

The navigation system used one GNSS antenna on the UGV and no inertial measurement unit (IMU). Motion heading was determined from the displacement between consecutive RTK-GNSS position observations, using the method described in Section 2.3.2. The heading estimator uses the direction of translation as an approximation of UGV orientation during forward motion. The RTK-GNSS position and programmed reference path were used for both navigation feedback and reference-relative performance evaluation. Receiver specifications characterize nominal positioning capability, whereas the field measurements characterize the integrated navigation system.

Figure 8 illustrates the execution workflow. A GNSS reader thread parses GNGGA or GPGGA messages and places valid latitude and longitude observations in a queue. The first GNSS position defines the local coordinate origin and the initial point of the waypoint sequence. The navigation loop reads successive positions, selects the active segment, computes tracking errors, filters the feedback signals, generates steering and speed commands, and logs the navigation variables in a comma-separated values (CSV) file. A separate Jetson serial thread transmits the latest motion commands as JavaScript Object Notation (JSON) packets containing speed and angular rate at 115,200 baud, with a 0.1 s delay between transmissions. The Feather M4 interfaces with the drivetrain through the CAN bus. The waypoint arrival and holding logic is described in Section 2.3.3.

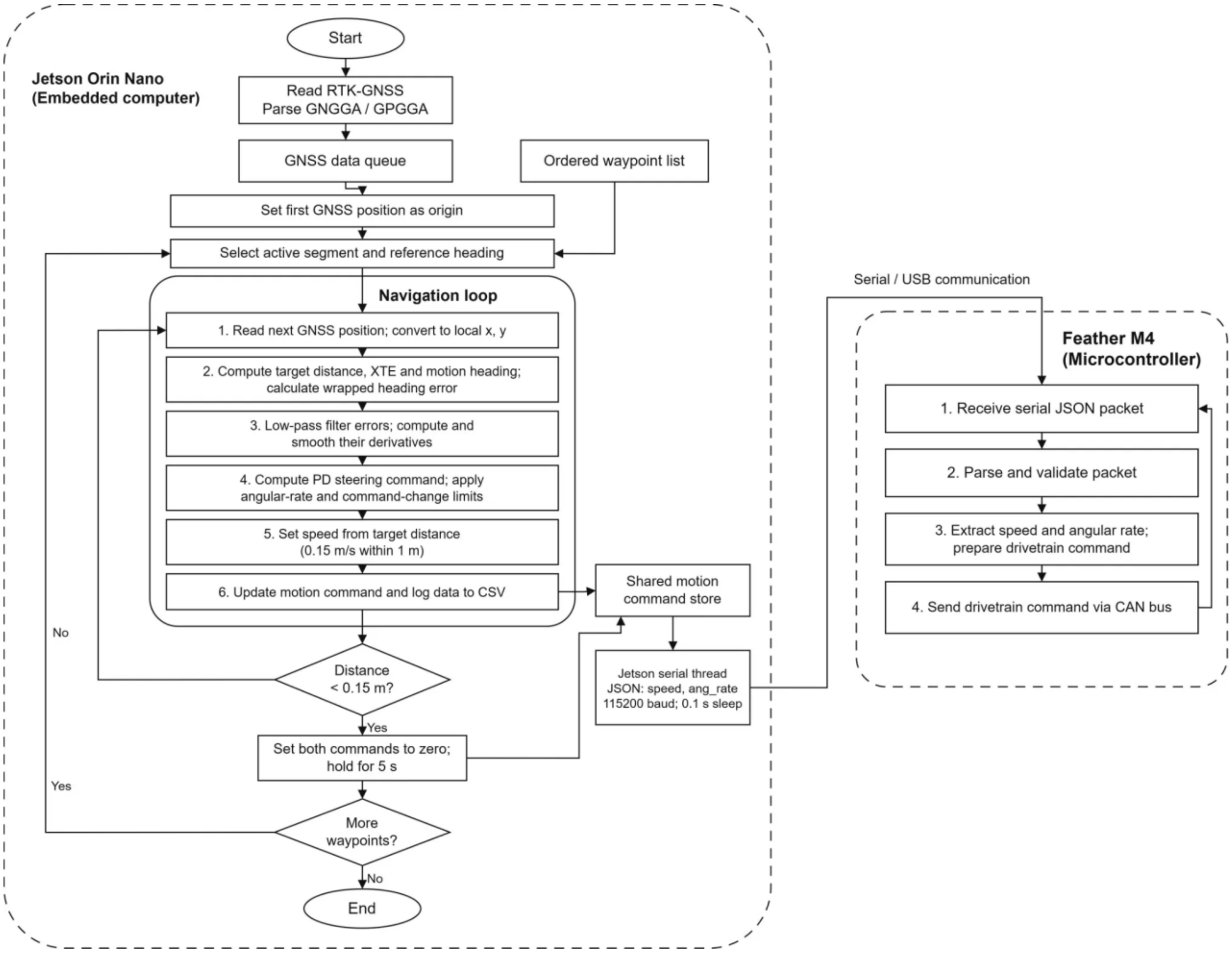

*Figure 8. Software architecture and execution workflow of the developed RTK-GNSS-based UGV navigation system, including GNSS acquisition, sequential navigation, command generation, data logging and communication between the Jetson Orin Nano and Feather M4.*

### 2.3.2 Cross-track-error-based path tracking

The navigation algorithm converts geographic coordinates to local Cartesian coordinates using a local equirectangular approximation. Let $\phi$ and $\lambda$ denote latitude and longitude in radians, $\phi_0$ and $\lambda_0$ denote the latitude and longitude of the first GNSS observation (in radians), and $R = 6371000$ m denote the Earth radius used in the code. The local east and north coordinates are calculated as:

$$x = R(\lambda - \lambda_0)\cos\left(\frac{\phi+\phi_0}{2}\right), \qquad y = R(\phi - \phi_0) \tag{3}$$

As shown in Figure 7b, $A = (A_x, A_y)$ and $B = (B_x, B_y)$ are the start and end points of the active reference segment, and $P = (P_x, P_y)$ is the current UGV position. The signed perpendicular distance (m) $e_{\mathrm{XTE}}$ to the directed reference line is calculated using Equation (4), consistent with the use of lateral deviation for agricultural guidance evaluation (Rounsaville et al., 2016). Positive XTE indicates that the UGV is on the right side of the directed path, while negative XTE indicates the left side. The code returns zero XTE for a zero-length segment.

$$e_{\text{XTE}} = \frac{(P_x-A_x)(B_y-A_y)-(P_y-A_y)(B_x-A_x)}{\sqrt{(B_x-A_x)^2+(B_y-A_y)^2}} \tag{4}$$

The reference heading $\psi_r$ is calculated from the active segment using Equation (5). Let the index k identify the current position observation and k−1 the preceding observation. For consecutive local GNSS positions $P_{k-1}$ and $P_k$, the displacement components are $\Delta x_k = P_{x,k} - P_{x,k-1}$ and $\Delta y_k = P_{y,k} - P_{y,k-1}$. The function atan2 is the four-quadrant inverse tangent, which gives a direction in radians. The instantaneous motion heading $h_k$ is calculated using Equation (6) when the displacement magnitude is at least 0.08 m.

$$\psi_r = \text{atan2}(B_y - A_y, B_x - A_x) \tag{5}$$

$$h_k = \text{atan2}(\Delta y_k, \Delta x_k) \tag{6}$$

The heading estimate $\psi_k$ is the circular mean of the most recent $N$ accepted motion headings, where $N \leq 10$ (Figure 7c). When the displacement between consecutive observations is below 0.08 m, the previous heading estimate is retained. Each heading in the circular averaging window is indexed by j, from 1 to N. The signed heading error $e_H$ (rad) is calculated from the difference between the reference heading and the motion heading, wrapped to the interval from $-\pi$ to $\pi$. This convention produces a positive heading error when a positive angular velocity is required to align the UGV with the reference direction.

$$\psi_k = \text{atan2}\left(\sum_{j=1}^{N} \sin h_j, \sum_{j=1}^{N} \cos h_j\right) \tag{7}$$

$$e_H = \text{atan2}\left(\sin(\psi_r - \psi_k), \cos(\psi_r - \psi_k)\right) \tag{8}$$

### 2.3.3 Controller development and fine-tuning

The XTE-based controller was developed through four sequential stages (Table 1). Proportional feedback (P) scales the current error, while derivative feedback (D) scales its rate of change. PD combines these two actions, and each gain determines the strength of its contribution to the angular velocity command. Low-pass filtering (LPF) attenuates rapid variations in the measured feedback signal. A control update is one execution of the navigation loop; the angular velocity limit caps the command magnitude, and the angular-command change limit caps the change per update. The first stage used proportional feedback (XTE + P), which produced substantial lateral oscillations. Derivative feedback (XTE + PD) was introduced to damp the response to changing errors. The observed oscillations decreased, although lateral deviations remained. Low-pass filtering (XTE + PD + LPF) was then introduced to attenuate fluctuations in the GNSS-derived feedback signals. Figure 9 illustrates the observed progression using qualitative trajectories. The fourth stage refined the filtered PD controller through field tuning and was selected for the final field evaluation in Section 2.4.

For the tuning trials, raw XTE refers to the unfiltered signed lateral deviation, and P95 denotes the 95th percentile of its absolute magnitude (the error at or below which 95% of absolute XTE observations fall). The development trials were conducted along the straight reference path at Site

A (defined in Section 2.4.1), nominally 111 m long. The recorded proportional-only run at 0.75 m/s covered approximately 46.8 m before ending and had a P95 absolute raw XTE of 139 cm. The unfiltered PD stage informed the subsequent addition of filtering through field observations. The initial and fine-tuned filtered PD configurations were evaluated at 0.50, 0.75, and 1.00 m/s, with one recorded run per speed for each configuration. These six runs covered approximately 111 m each and are presented in Figure 10. The development sequence was used for controller selection and tuning, rather than as a replicated head-to-head comparison of all four configurations.

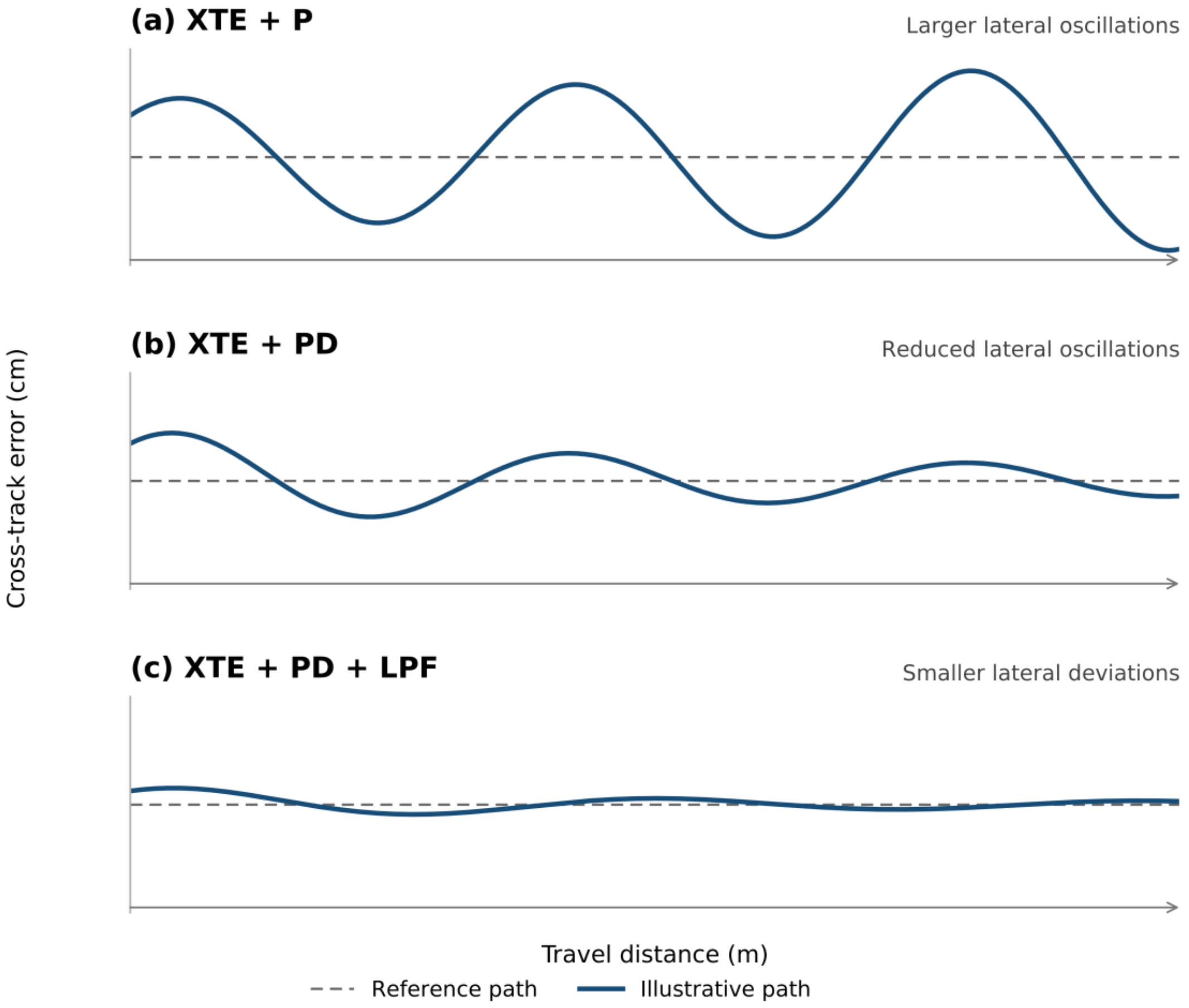

*Figure 9. Illustration of field-observed tracking behavior during successive controller development stages: (a) XTE + P, (b) XTE + PD, and (c) XTE + PD + LPF. The curves depict the observed behavior qualitatively. The curves are unscaled.*

*Table 1. XTE controller development stages and tuning parameters. Gain pairs are listed in XTE, then heading-error order; filter coefficients are listed in error, then derivative order.*

| Stage | Controller configuration | Development focus and settings |
| --- | --- | --- |
| 1 | XTE + P | Direct lateral feedback; proportional gains 0.80 (XTE) and 0.40 (angle). |
| 2 | XTE + PD | Derivative feedback introduced to damp lateral oscillations. |

| Stage | Controller configuration | Development focus and settings |
| --- | --- | --- |
| 3 | XTE + PD + LPF (initial tuning) | P gains 0.45, 0.22; D gains 0.40, 0.18; error and derivative filter coefficients 0.24, 0.32; command change limit 0.030 rad/s per update. |
| 4 | XTE + PD + LPF (final tuning) | P gains 0.40, 0.20; D gains 0.50, 0.22; error and derivative filter coefficients 0.24, 0.32; command change limit 0.025 rad/s per update. |

The initial filtered PD configuration yielded P95 absolute raw XTE values of 8.0, 9.0, and 9.0 cm at 0.50, 0.75, and 1.00 m/s, respectively (Figure 10a–c). Residual oscillations motivated a reduction in the XTE and heading proportional gains from 0.45 to 0.40 and 0.22 to 0.20, respectively. The derivative gains were increased from 0.40 to 0.50 and 0.18 to 0.22 to increase damping. The angular-command change limit was reduced from 0.030 to 0.025 rad/s per control step. The angular velocity limit and both filtering coefficients remained unchanged. The combined adjustments yielded P95 values of 2.8, 6.5, and 2.5 cm at the respective speeds (Figure 10d–f), corresponding to reductions of 65.0%, 27.8%, and 72.2% relative to the initial tuning runs. The initial and final records used raw XTE resolutions of 0.01 and 0.001 m, respectively. These observations supported the selection of the fine-tuned configuration for the formal evaluation.

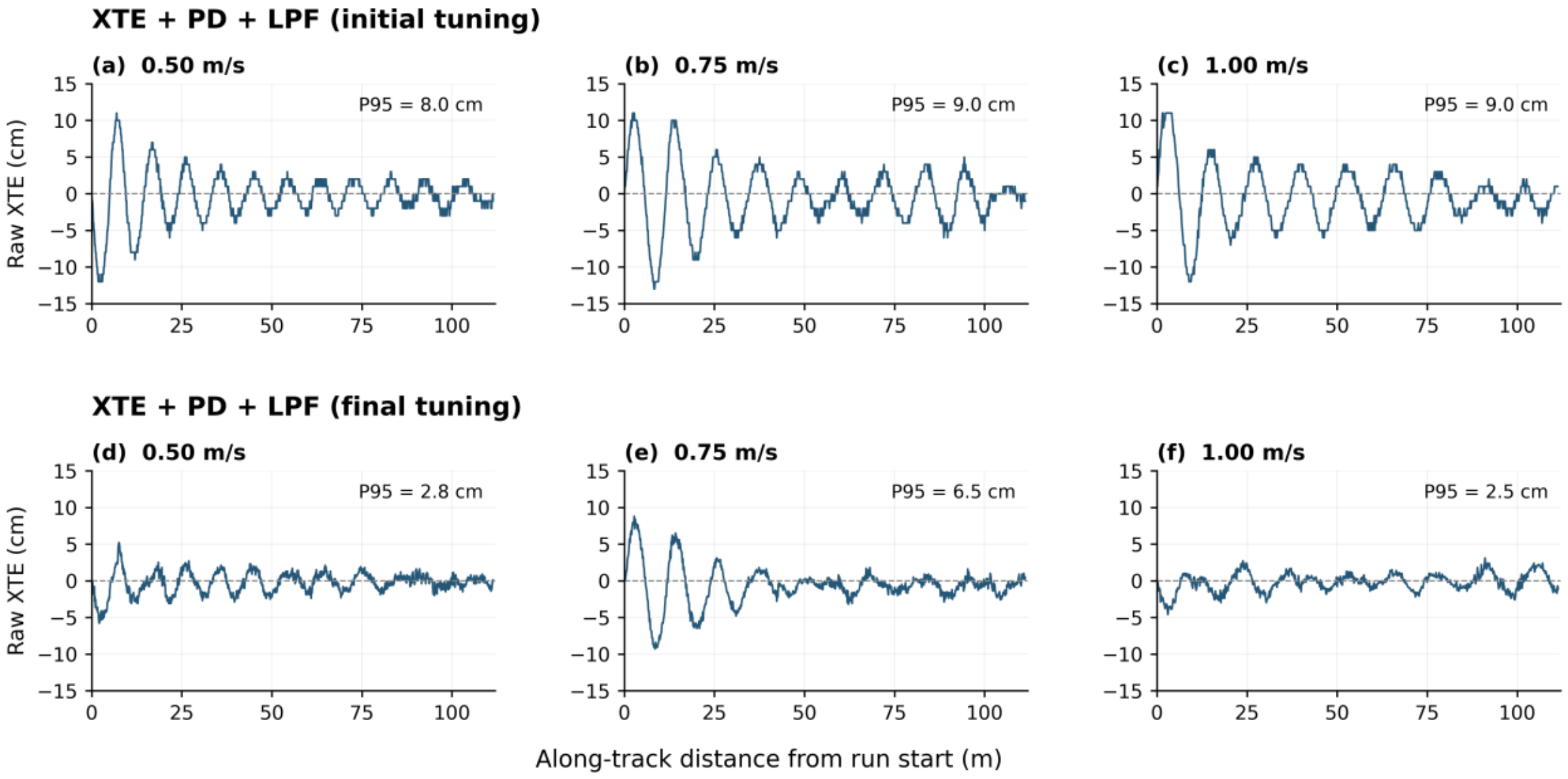

*Figure 10. Raw signed cross-track error during initial (a–c) and final (d–f) tuning of XTE + PD + LPF at Site A. P95 denotes the 95th percentile of absolute raw XTE. Along-track distance is measured from the run start.*

The final implemented controller (Figure 7c) applies a first-order low-pass filter (LPF) independently to XTE and heading error. Let $e_k$ denote either raw XTE (m) or raw heading error (rad) at control update $k$, $e_{f,k}$ denote its filtered value (subscript f), and $\alpha = 0.24$ denote the dimensionless filter coefficient. Subscript k−1 refers to the preceding control update. Filtering reduces high-frequency fluctuations in feedback and limits their influence on derivative action (Åström & Murray, 2021). The implemented filter is:

$$e_{f,k} = (1 - \alpha)e_{f,k-1} + \alpha e_k \tag{9}$$

The derivative is calculated from successive filtered errors and smoothed using a second first-order filter. Let $\dot{e}_{f,k}$ denote the smoothed derivative (m/s for XTE or rad/s for heading error), $\beta = 0.32$ denote the dimensionless derivative filter coefficient, and $\Delta t_k$ denote the elapsed control interval (s). The code uses 0.10 s for the first update and bounds subsequent elapsed intervals between 0.05 and 0.20 s. The derivative filter is expressed as:

$$\dot{e}_{f,k} = (1 - \beta)\dot{e}_{f,k-1} + \beta \frac{e_{f,k} - e_{f,k-1}}{\Delta t_k} \tag{10}$$

The PD steering command combines proportional and derivative contributions from the filtered XTE $e_{\mathrm{XTE},f}$ and heading error $e_{H,f}$. The subscript H identifies heading error, and subscripts P and D identify proportional and derivative feedback gains, respectively. The final gains are $K_{P,\mathrm{XTE}} = 0.40$, $K_{P,H} = 0.20$, $K_{D,\mathrm{XTE}} = 0.50$, and $K_{D,H} = 0.22$. The corresponding smoothed error derivatives are denoted by $\dot{e}_{\mathrm{XTE},f}$ and $\dot{e}_{H,f}$. The unconstrained PD angular velocity command (rad/s) is:

$$\omega_{\mathrm{PD}} = K_{P,\mathrm{XTE}} e_{\mathrm{XTE},f} + K_{P,H} e_{H,f} + K_{D,\mathrm{XTE}} \dot{e}_{\mathrm{XTE},f} + K_{D,H} \dot{e}_{H,f} \tag{11}$$

Saturation means bounding a command within its allowed range. The code first saturates the angular velocity command to $\pm 0.28$ rad/s and then limits the change from the previous angular command to 0.025 rad/s per update. The LPF and derivative smoothing reduce abrupt changes in the feedback terms, while the steering limits constrain the command sent to the drivetrain. Integral action was not included. These processing steps are shown in Figure 7c and their execution sequence is shown in Figure 8.

Target distance $d$ (m) is calculated from the current GNSS coordinates and the active waypoint using the Haversine formula, which estimates the great-circle distance between geographic coordinates. At distances greater than 1.0 m, the UGV travels at the commanded nominal travel speed (the setpoint rather than measured speed) of 0.50, 0.75, or 1.00 m/s. At distances of 1.0 m or less, the commanded speed is reduced to 0.15 m/s. When $d < 0.15$ m, the software sets both linear and angular velocity commands to zero, holds for 5 s, and advances to the next waypoint. The final waypoint terminates navigation. The acceptance position is recorded before the stop command, as shown in Figure 8. The same final controller gains, filters and waypoint logic were used in the straight-line and waypoint test code scripts.

### 2.3.4 Local closed-loop error analysis

The simplified analysis in Figure 7d explains how proportional and derivative feedback act on small tracking deviations. Let $e_y = -e_{\mathrm{XTE}}$ denote the left-positive lateral error (m) and $e_\psi = -e_H$ denote the heading error (rad) relative to a straight reference path. For the ideal kinematic model in Equation (1), the local error dynamics are:

$$\dot{e}_y = v \sin e_\psi \approx v e_\psi, \qquad \dot{e}_\psi = \omega \tag{12}$$

For this theoretical model only, the filtering, command constraints, and delays are omitted. Using the sign convention in Equation (12), the ideal continuous-time PD feedback is written with positive gains $K_{P,y}$, $K_{D,y}$, $K_{P,\psi}$ and $K_{D,\psi}$ corresponding to the lateral and heading feedback gains in Equation (11):

$$\omega = -K_{P,y} e_y - K_{D,y} \dot{e}_y - K_{P,\psi} e_\psi - K_{D,\psi} \dot{e}_\psi \tag{13}$$

For a constant positive forward speed $v$ and small heading errors, differentiating the lateral-error relationship and substituting Equation (13) yields the local second-order lateral-error equation, where a double overdot denotes the second time derivative:

$$\left(1 + K_{D,\psi}\right) \ddot{e}_y + \left(K_{P,\psi} + v K_{D,y}\right) \dot{e}_y + v K_{P,y} e_y = 0 \tag{14}$$

Equation (14) has positive coefficients for positive gains and forward speed. The idealized second-order model therefore has locally convergent error dynamics (Åström & Murray, 2021). This explains the restoring and damping roles of the feedback gains. Equations (12)–(14) are a theoretical interpretation of the feedback law, not additional calculations executed by the navigation software. The analysis does not establish stability of the complete sampled-data controller with filtering, heading-estimation delay, steering limits, drivetrain dynamics and slip. Field evaluation was used to characterize the performance of the implemented controller.

## 2.4 Final field evaluation of the fine-tuned controller using ASABE-based procedures

### 2.4.1 Test sites and reference path setup

The fine-tuned XTE + PD + LPF controller (Table 1, stage 4) was evaluated at two sites at the R. R. Foil Plant Science Research Center of the Mississippi Agricultural and Forestry Experiment Station (MAFES) at Mississippi State University. Site A was a straight, flat gravel road without plants, and Site B was a cotton field with a reference path between crop rows (Figure 11). Both sites used nominal 111 m reference paths and the same commanded speeds and waypoint spacings. Site A was selected to evaluate navigation performance on a flat gravel road, while Site B was selected to evaluate performance under actual cotton-field conditions.

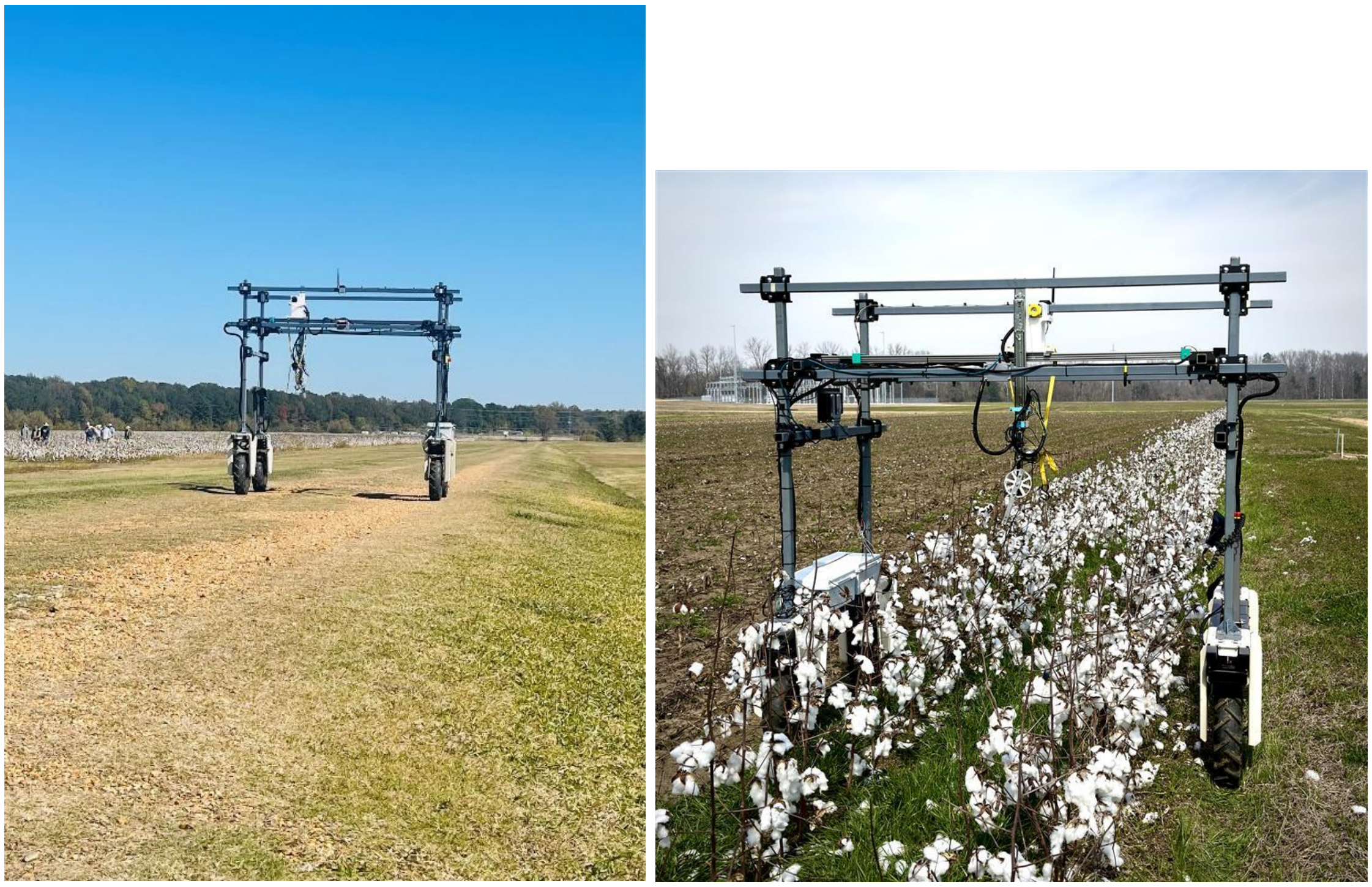

*Figure 11. Experimental sites: (a) Site A, straight gravel road without plants, and (b) Site B, cotton field.*

The nominal reference paths were approximately 111 m long at both sites (Figure 12). Straight-line guidance was evaluated in both travel directions. For the separate waypoint navigation tests, target coordinates were generated along each reference line at regular intervals using ArcGIS Pro.

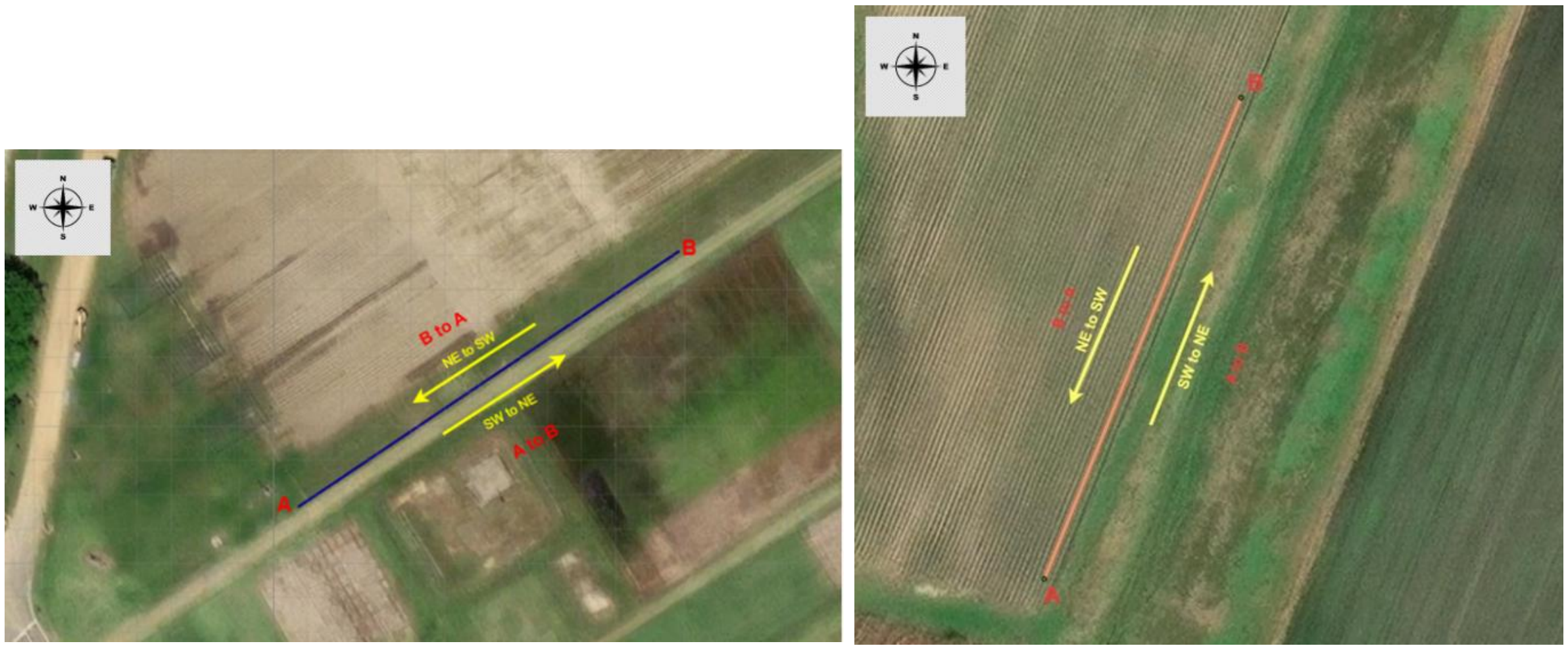

*Figure 12. Nominal straight reference paths and travel directions at Site A and Site B.*

### 2.4.2 ASABE-based straight-line guidance and waypoint navigation tests

Straight-line guidance testing used the bidirectional straight-path evaluation approach of ASABE/ISO 12188-2 (2012). The protocol included short-term repeatability and nominal 1-hour and 24-hour revisit tests at each commanded speed (Figure 13). The letters A and B in the travel directions denote the two endpoints of a reference path, not Site A and Site B. A pass is one traversal of the path. Consecutive A-to-B and B-to-A passes formed the short-term test. The revisit procedures paired the initial bidirectional passes with additional passes at the designated revisit interval. The 1-hour and 24-hour designations refer to the planned test protocol. Repeated passes with temporal separation have also been used in agricultural guidance evaluation to characterize repeatability (Harbuck et al., 2006).

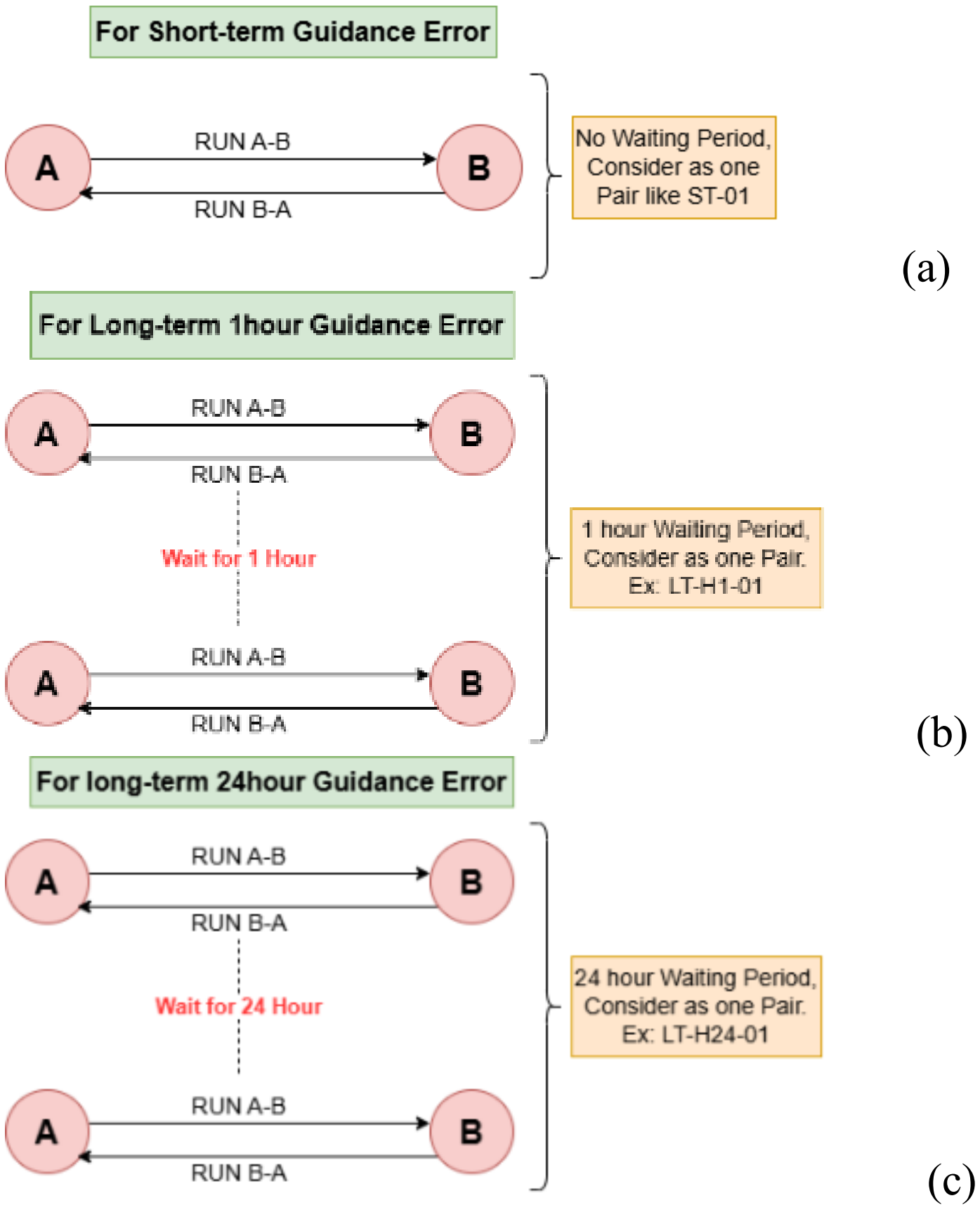

*Figure 13. Straight-line guidance test procedures: (a) short-term repeatability, (b) nominal 1-hour revisit, and (c) nominal 24-hour revisit.*

Waypoint navigation was evaluated separately from the ASABE-based straight-line tests. Target coordinates were placed at regular intervals of 4, 8, and 16 m on the nominal 111 m reference paths. The fine-tuned controller sequentially selected the active waypoint, reduced speed within the 1 m approach zone, and issued a stop command when the measured target distance was below 0.15 m. After a 5 s hold, the next target became active. Tests at nominal travel speeds of 0.50, 0.75, and 1.00 m/s characterized tracking and waypoint acceptance across the three target spacings.

### 2.4.3 Test speeds, waypoint spacings, and data logging

The commanded speeds were 0.50, 0.75, and 1.00 m/s at both sites. The straight-line test protocol included three directional pairs (each comprising a first and a second traversal) at each speed for each short-term or revisit classification. Waypoint navigation used one run per speed-spacing combination at each site. The navigation system recorded geographic and local Cartesian positions, raw and filtered XTE, raw and filtered heading error, derivative terms, angular command contributions, angular velocity commands, commanded speed, and distance to the target. These logged quantities were used to evaluate the final controller.

## 2.5 Evaluation metrics

Straight-line tracking and waypoint acceptance were evaluated in the RTK-GNSS reference frame using the recorded UGV position and the programmed reference path or waypoint coordinates. The following metrics characterize the lateral tracking and target acceptance performance of the fine-tuned controller at Site A and Site B.

### 2.5.1 Straight-line guidance metrics

Cross-track error (XTE) is a principal measure of straight-line navigation performance in agricultural guidance systems because it quantifies lateral departure from the reference path (Gomez-Gil et al., 2011; Nguyen & Cho, 2023; Rounsaville et al., 2016). The short-term and revisit guidance summaries and speed-wise guidance plots use filtered XTE, obtained using the LPF in Section 2.3.3, to characterize the lateral feedback signal used by the controller and reduce the influence of short-term measurement fluctuations. Raw XTE is also reported as the unfiltered geometric deviation of the RTK-GNSS position from the reference line, allowing separate characterization of tracking and signal conditioning on the same runs. Filtering alone does not establish a reduction in physical tracking error.

The XTE data were summarized using the median absolute cross-track error (P50 |XTE|), 95th percentile absolute cross-track error (P95 |XTE|), maximum absolute cross-track error (Max), median signed cross-track error (bias), and standard deviation (SD) of signed XTE. P50 represented the median or typical absolute lateral deviation, while P95 represented the error at or below which 95% of the absolute XTE samples occurred. The maximum |XTE| represented the largest observed lateral deviation. Bias was used to determine whether the UGV tended to travel consistently on one side of the reference line, while standard deviation described the overall spread of the signed tracking errors. The vertical bars in |XTE| denote absolute magnitude, without regard to the side of the path. Heading-error SD describes the spread of angular deviations. The root mean square (RMS) of the angular-command contribution describes the typical magnitude of each feedback channel, calculated as the square root of the mean of its squared command contributions (rad/s). The XTE and heading contributions are calculated separately by combining the corresponding proportional and derivative terms of Equation (11), before command limiting. Heading-error SD and each angular-command RMS are calculated from the pooled logged samples for each site and speed.

For each site and commanded speed, consecutive passes were combined into directional pairs. Short-term and revisit summaries were grouped according to the experimental protocol. Pair identifiers ST, LT-H1, and LT-H24 denote short-term, Long Term 1-hour, and Long Term 24-hour revisit pairs, respectively; the numerical suffix identifies a pair within a site and test classification. Paired Wilcoxon signed-rank tests (Wilcoxon, 1945) were applied to pair-level P95 values to compare raw and filtered XTE and the first and second passes within each pair. For each pair, the raw-minus-filtered difference subtracts the filtered P95 from the raw P95, calculated from the combined samples of both passes. The second-minus-first difference subtracts the raw P95 of the first pass from the raw P95 of the second pass. The reported difference for each site is the median of these paired differences (cm). Positive differences indicate higher raw than filtered P95, or higher raw P95 in the second pass, respectively. The Wilcoxon signed-rank test assesses whether paired differences show a systematic departure from zero. A p-value is the probability, under the test null hypothesis and its assumptions, of a result at least as extreme as the observed test statistic. A threshold of 0.05 was used to interpret statistical significance. Each pair served as the analysis unit, rather than treating individual GNSS samples as independent observations. Speed-associated patterns were evaluated descriptively. Statistical comparisons characterize within-study associations under the tested conditions.

### 2.5.2 Waypoint acceptance metrics

Waypoint acceptance was evaluated using the geometric quantities illustrated in Figure 14. Let $T$ denote the commanded waypoint, $P$ denote the recorded UGV position at waypoint acceptance, and $Q$ denote the perpendicular projection of $P$ onto the reference path. The radial acceptance distance ($E_R$, m) is the distance between $P$ and $T$. The along-track residual ($\Delta x$, m) is measured along the reference path relative to the commanded waypoint, and its magnitude ($|\Delta x|$) is the distance between $Q$ and $T$. The signed lateral residual ($\Delta y$, m) represents the perpendicular deviation of $P$ from the reference path, with positive values to the right of the direction of travel. The dashed circle represents the predefined arrival boundary with radius $r_a$ = 0.15 m, and the arrow indicates the direction of travel. For the collinear waypoint sequences, their geometric relationship is:

$$E_R = \sqrt{(\Delta x)^2 + (\Delta y)^2} \tag{15}$$

The radial distance $E_R$ was obtained from the logged distance to the target and $\Delta y$ from the raw XTE at acceptance. The along-track residual magnitude was estimated from Equation (15) as:

$$\text{abs}(\Delta x) = \sqrt{\max(0, E_R^2 - (\Delta y)^2)} \tag{16}$$

An intermediate waypoint is a target other than the start and final endpoints. Intermediate target transitions were identified in the recorded data from a logged target distance at or below 0.15 m followed by an increase of more than 1 m. The logged distance is rounded to 0.01 m, whereas the implemented arrival decision uses the unrounded distance strictly below 0.15 m. The last recorded position before the target transition was retained. The start and final endpoints were excluded, yielding 27, 13, and 6 intermediate targets per run at nominal spacings of 4, 8, and 16 m, respectively. These metrics describe the acceptance position, not the final settled position after stopping.

The mean, median (P50), 95th percentile (P95), maximum, and sample standard deviation of radial acceptance distance were calculated for each speed-spacing combination. The symbol n denotes the number of intermediate waypoint acceptance events included in each run. The mean absolute along-track residual $\mathrm{abs}(\Delta x)$ and the mean signed lateral residual $\Delta y$ were summarized separately to characterize the direction and magnitude of positional deviation at target acceptance.

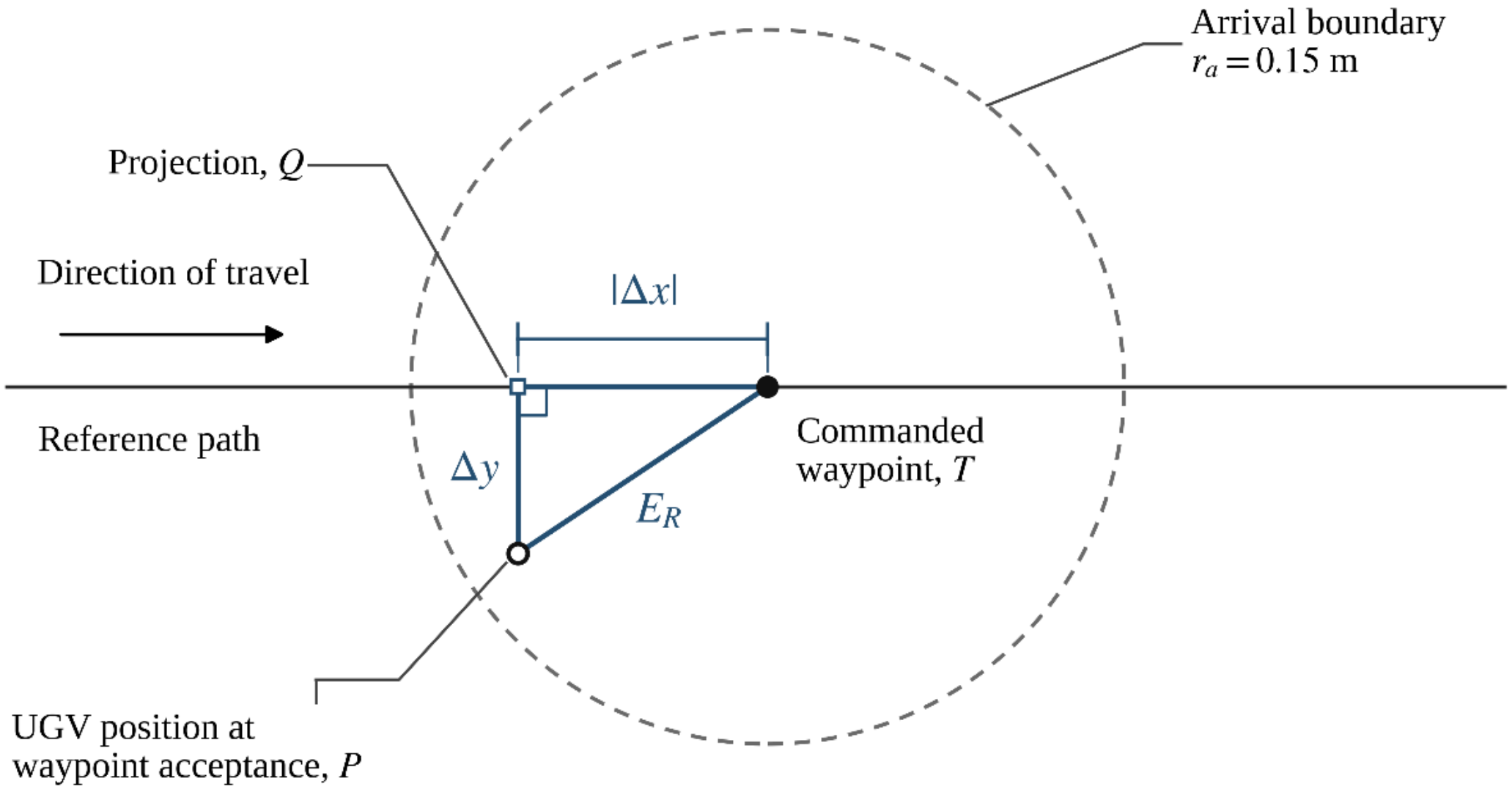

*Figure 14. Geometric representation of waypoint acceptance showing the along-track residual, lateral residual, radial acceptance distance, arrival boundary, and direction of travel.*

# 3. Results

## 3.1 Straight-line guidance performance

The fine-tuned controller was evaluated at three commanded speeds at Site A and Site B. The ASABE-based short-term, nominal 1-hour and nominal 24-hour revisit results are presented using the same error metrics, speeds and directional-pair identifiers for each site. Overall raw and filtered XTE and controller feedback characteristics are reported separately.

### 3.1.1 Short-term repeatability

For the short-term tests, filtered P50 absolute XTE ranged from 0.9 to 1.7 cm at Site A and from 0.8 to 1.2 cm at Site B. The corresponding P95 ranges were 3.6 to 6.9 cm and 2.5 to 3.8 cm, respectively (Table 2).

*Table 2. Short-term straight-line guidance performance at Site A and Site B, using filtered XTE (cm).*

| | | Site A | | | | Site B | | | |
|---|---|---|---|---|---|---|---|---|---|
| **Pair** | **Speed (m/s)** | **P50** | **P95** | **Max** | **SD** | **P50** | **P95** | **Max** | **SD** |
| ST-01 | 1.00 | 1.5 | 5.9 | 12.5 | 2.9 | 1.2 | 3.8 | 13.5 | 2.4 |
| ST-02 | 1.00 | 1.7 | 6.9 | 12.6 | 3.2 | 1.2 | 3.3 | 4.7 | 1.5 |
| ST-03 | 1.00 | 1.3 | 6.3 | 9.5 | 2.7 | 1.1 | 3.6 | 5.5 | 1.5 |
| ST-04 | 0.75 | 1.5 | 4.1 | 7.7 | 2.2 | 0.9 | 3.3 | 5.3 | 1.4 |
| ST-05 | 0.75 | 1.6 | 6.3 | 12.0 | 2.9 | 1.1 | 3.7 | 8.3 | 1.6 |
| ST-06 | 0.75 | 1.4 | 4.9 | 8.6 | 2.3 | 0.8 | 3.0 | 5.0 | 1.3 |
| ST-07 | 0.50 | 1.0 | 3.6 | 9.4 | 1.9 | 0.9 | 2.9 | 9.0 | 1.6 |
| ST-08 | 0.50 | 1.6 | 6.5 | 11.2 | 3.0 | 1.1 | 3.4 | 7.9 | 1.7 |
| ST-09 | 0.50 | 0.9 | 3.7 | 8.2 | 1.6 | 0.9 | 2.5 | 5.0 | 1.3 |

### 3.1.2 Nominal 1-hour revisit performance

For the nominal 1-hour revisit tests, filtered P50 absolute XTE ranged from 0.7 to 1.8 cm at Site A and from 0.9 to 1.5 cm at Site B. The corresponding P95 ranges were 3.2 to 6.8 cm and 2.6 to 4.3 cm, respectively (Table 3).

*Table 3. Nominal 1-hour revisit straight-line guidance performance at Site A and Site B, using filtered XTE (cm).*

| | | Site A | | | | Site B | | | |
|---|---|---|---|---|---|---|---|---|---|
| **Pair** | **Speed (m/s)** | **P50** | **P95** | **Max** | **SD** | **P50** | **P95** | **Max** | **SD** |
| LT-H1-01 | 1.00 | 1.6 | 6.0 | 9.1 | 2.8 | 1.5 | 4.3 | 7.6 | 2.2 |
| LT-H1-02 | 1.00 | 1.6 | 6.6 | 14.0 | 3.2 | 1.3 | 3.5 | 5.4 | 1.8 |
| LT-H1-03 | 1.00 | 1.8 | 6.8 | 11.9 | 3.1 | 1.2 | 3.4 | 5.6 | 1.7 |
| LT-H1-04 | 0.75 | 1.1 | 5.3 | 13.1 | 2.4 | 1.1 | 3.4 | 8.9 | 1.7 |
| LT-H1-05 | 0.75 | 0.8 | 5.5 | 10.1 | 2.2 | 1.0 | 3.3 | 7.6 | 1.7 |
| LT-H1-06 | 0.75 | 1.2 | 5.8 | 13.6 | 2.7 | 1.2 | 3.2 | 5.4 | 1.6 |
| LT-H1-07 | 0.50 | 0.7 | 3.2 | 7.1 | 1.4 | 0.9 | 2.9 | 5.9 | 1.5 |
| LT-H1-08 | 0.50 | 0.8 | 3.9 | 7.2 | 1.6 | 0.9 | 2.9 | 4.3 | 1.4 |
| LT-H1-09 | 0.50 | 0.9 | 4.7 | 10.3 | 1.9 | 0.9 | 2.6 | 4.7 | 1.3 |

### 3.1.3 Nominal 24-hour revisit performance

For the nominal 24-hour revisit tests, filtered P50 absolute XTE ranged from 0.8 to 1.7 cm at Site A and from 0.9 to 1.4 cm at Site B. The corresponding P95 ranges were 3.2 to 7.5 cm and 2.6 to 3.8 cm, respectively (Table 4). Across the three test classifications, Site B generally exhibited lower P95 values than Site A. Pair identifiers refer to repetitions within each site, rather than matched observations between sites.

*Table 4. Nominal 24-hour revisit straight-line guidance performance at Site A and Site B, using filtered XTE (cm).*

| | | Site A | | | | Site B | | | |
|---|---|---|---|---|---|---|---|---|---|
| **Pair** | **Speed (m/s)** | **P50** | **P95** | **Max** | **SD** | **P50** | **P95** | **Max** | **SD** |
| LT-H24-01 | 1.00 | 1.7 | 6.0 | 12.5 | 2.9 | 1.3 | 3.8 | 13.5 | 2.2 |
| LT-H24-02 | 1.00 | 1.6 | 6.8 | 14.0 | 3.2 | 1.4 | 3.3 | 4.7 | 1.7 |
| LT-H24-03 | 1.00 | 1.5 | 7.5 | 11.9 | 3.2 | 1.2 | 3.4 | 5.6 | 1.6 |
| LT-H24-04 | 0.75 | 1.1 | 4.3 | 8.0 | 2.0 | 1.0 | 3.5 | 5.3 | 1.6 |
| LT-H24-05 | 0.75 | 1.3 | 6.4 | 12.0 | 2.8 | 1.0 | 3.5 | 8.3 | 1.7 |
| LT-H24-06 | 0.75 | 1.4 | 5.8 | 13.6 | 2.7 | 1.0 | 3.0 | 5.4 | 1.5 |
| LT-H24-07 | 0.50 | 0.8 | 3.2 | 9.4 | 1.6 | 0.9 | 2.9 | 9.0 | 1.5 |
| LT-H24-08 | 0.50 | 1.0 | 5.3 | 11.2 | 2.4 | 1.0 | 3.1 | 7.9 | 1.6 |
| LT-H24-09 | 0.50 | 0.9 | 4.4 | 10.3 | 1.9 | 0.9 | 2.6 | 5.0 | 1.3 |

### 3.1.4 Overall path tracking performance

The raw XTE distributions showed small median absolute errors at both sites. Pooled P50 was 1.2 cm at Site A and 1.1 cm at Site B, while P95 was 5.5 and 3.5 cm, respectively. Table 5 compares raw and filtered signals from the same runs.

*Table 5. Pooled RTK-GNSS-referenced raw and filtered cross-track errors for straight-line guidance (cm).*

| Site | Signal | P50 | P95 | Max | Bias | SD |
|---|---|---|---|---|---|---|
| Site A | Raw | 1.2 | 5.5 | 15.1 | -0.3 | 2.5 |
| Site A | Filtered | 1.1 | 5.3 | 14.0 | -0.3 | 2.4 |
| Site B | Raw | 1.1 | 3.5 | 14.7 | -0.4 | 1.8 |
| Site B | Filtered | 1.0 | 3.2 | 13.5 | -0.4 | 1.6 |

Filtered P95 values were 5.3 cm at Site A and 3.2 cm at Site B. Filtering narrowed the error-signal distributions for the recorded trajectories.

The Site B runs had a narrower pooled raw P95 and SD than the Site A runs. These differences describe the observed sites and recording conditions, not an isolated causal effect of crop or surface type.

### 3.1.5 Effects of travel speed, heading error and steering commands

Table 6 summarizes the median directional-pair P95 absolute XTE, heading-error standard deviation and RMS angular-command contributions across the three commanded speeds at each site. Absolute tracking deviations generally increased with commanded travel speed at both sites. The command contributions were calculated using the implemented feedback gains and logged controller signals.

*Table 6. Cross-track error, heading-error variability and angular-command contributions by commanded travel speed and site.*

| | | | P95 \|XTE\| (cm) | | Heading error SD (°) | | Angular command RMS (rad/s) | |
|---|---|---|---|---|---|---|---|---|
| **Site** | **Speed (m/s)** | **Pairs** | **Raw** | **Filtered** | **Raw** | **Filtered** | **XTE** | **Heading** |
| Site A | 0.50 | 9 | 4.0 | 3.9 | 6.3 | 4.0 | 0.0088 | 0.0210 |
| Site A | 0.75 | 9 | 5.1 | 4.9 | 7.7 | 4.8 | 0.0119 | 0.0255 |
| Site A | 1.00 | 9 | 6.7 | 6.3 | 8.7 | 5.5 | 0.0152 | 0.0290 |
| Site B | 0.50 | 9 | 3.0 | 2.9 | 5.7 | 3.6 | 0.0068 | 0.0193 |
| Site B | 0.75 | 9 | 3.6 | 3.3 | 6.7 | 4.3 | 0.0080 | 0.0227 |
| Site B | 1.00 | 9 | 4.1 | 3.6 | 7.7 | 4.9 | 0.0098 | 0.0258 |

The heading-related RMS contribution exceeds the XTE-related contribution across the speed-site conditions. This indicates that heading feedback remains important despite direct lateral-error feedback.

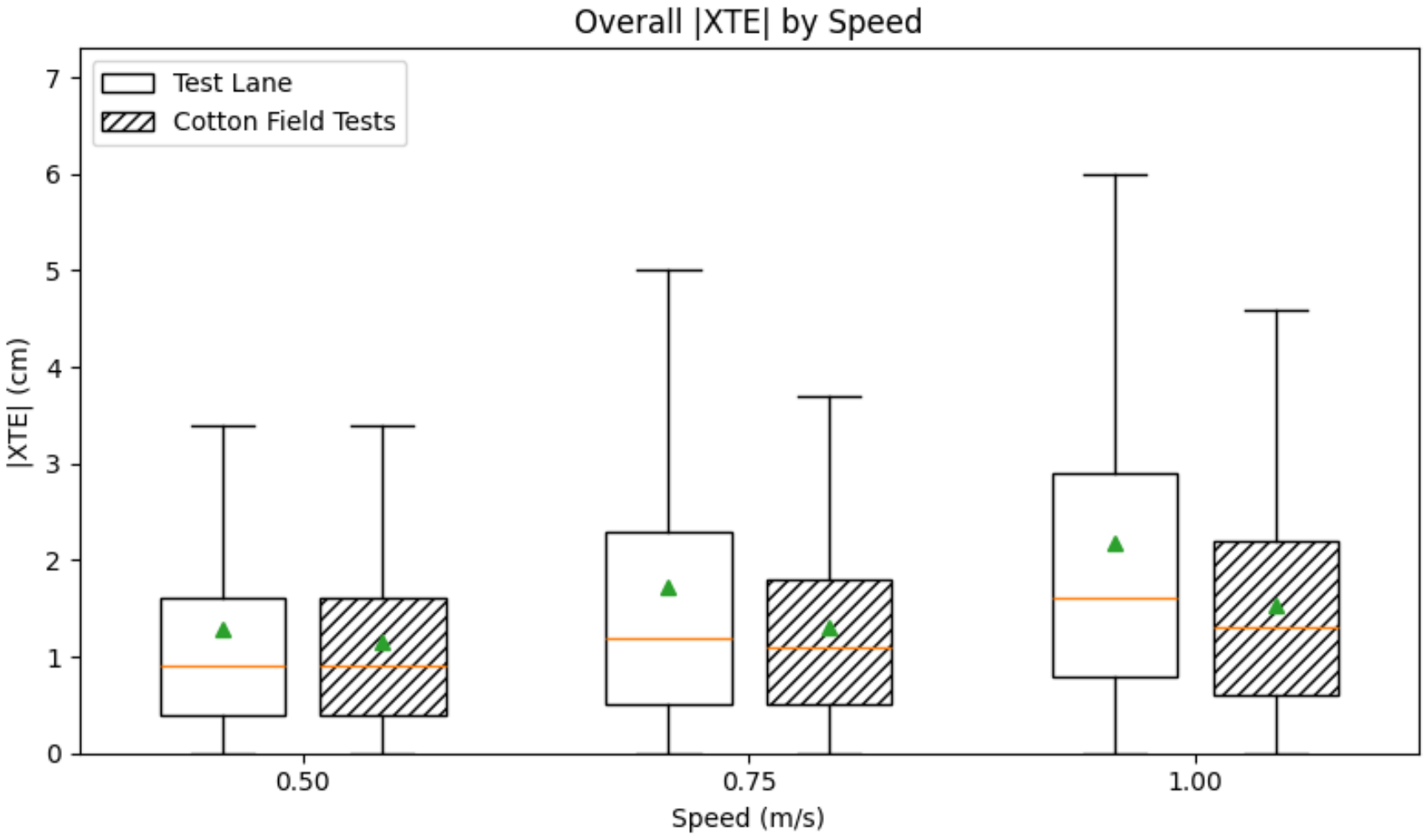

*Figure 15. Distribution of absolute filtered cross-track error during straight-line guidance by commanded travel speed and site. The plot labels Test Lane and Cotton Field Tests refer to Site A and Site B, respectively.*

### 3.1.6 Statistical comparison of guidance performance

Table 7 summarizes the two paired comparisons defined in Section 2.5.1. The raw-minus-filtered P95 difference was statistically significant at both sites ($p < 0.05$), indicating a reduction in the recorded error signal with filtering. The raw P95 difference between the second and first passes was statistically significant at Site B but not at Site A. This comparison characterizes within-pair tracking variation according to pass order.

*Table 7. Paired comparisons of P95 absolute XTE at Site A and Site B. Values are median paired differences. The first comparison uses raw and filtered P95 from combined pair samples. The second compares raw P95 for the second and first passes. The p-values correspond to the Wilcoxon signed-rank tests. Scientific notation e-06 denotes multiplication by $10^{-6}$.*

| Site | Median raw − filtered P95 (cm) | p-value | Median second − first raw P95 (cm) | p-value |
|---|---|---|---|---|
| Site A | 0.24 | 6.97e-06 | 0.68 | 0.118 |
| Site B | 0.30 | 5.38e-06 | 0.43 | 0.000644 |

## 3.2 Waypoint navigation performance

Waypoint navigation was evaluated at three commanded travel speeds and three waypoint spacings at each test site. Navigation performance was assessed based on the positional error recorded at waypoint acceptance.

### 3.2.1 Waypoint acceptance performance at Site A and Site B

Mean radial acceptance distances ranged from 13.6 to 14.2 cm at Site A and from 12.8 to 13.8 cm at Site B (Table 8). The overall means were 13.8 cm and 13.5 cm, respectively, close to the programmed 15 cm arrival radius. Signed lateral residuals remained small relative to the arrival radius. The common final approach speed of 0.15 m/s and arrival radius provide a plausible explanation for the limited variation across speed and spacing configurations.

*Table 8. Waypoint acceptance metrics at Site A (A) and Site B (B), in cm. $|\Delta x|$ denotes estimated along-track magnitude, $\Delta y$ denotes signed raw XTE, and n is the number of intermediate waypoint acceptance events per run. Mean radial distance, P50, P95, Max and SD refer to radial acceptance distance.*

| Site | Spacing (m) | Speed (m/s) | n | Mean $\lvert\Delta x\rvert$ | Mean $\Delta y$ | Mean radial | P50 | P95 | Max | SD |
|---|---|---|---|---|---|---|---|---|---|---|
| A | 4 | 1.00 | 27 | 13.4 | -0.8 | 14.0 | 14.0 | 15.0 | 15.0 | 1.0 |
| A | 4 | 0.75 | 27 | 13.7 | -0.7 | 13.9 | 14.0 | 15.0 | 15.0 | 0.9 |
| A | 4 | 0.50 | 27 | 13.5 | -0.5 | 13.6 | 14.0 | 15.0 | 15.0 | 1.1 |
| A | 8 | 1.00 | 13 | 13.4 | -0.3 | 13.6 | 14.0 | 15.0 | 15.0 | 1.0 |
| A | 8 | 0.75 | 13 | 13.4 | -0.6 | 13.6 | 14.0 | 15.0 | 15.0 | 1.2 |
| A | 8 | 0.50 | 13 | 13.5 | 0.5 | 13.6 | 14.0 | 14.4 | 15.0 | 0.8 |
| A | 16 | 1.00 | 6 | 12.7 | -1.9 | 13.7 | 14.0 | 14.8 | 15.0 | 1.0 |
| A | 16 | 0.75 | 6 | 14.0 | -0.7 | 14.2 | 14.0 | 15.0 | 15.0 | 0.8 |
| A | 16 | 0.50 | 6 | 13.8 | -0.5 | 13.8 | 14.0 | 15.0 | 15.0 | 1.2 |
| B | 4 | 1.00 | 27 | 13.5 | -0.8 | 13.6 | 13.0 | 15.0 | 15.0 | 0.9 |
| B | 4 | 0.75 | 27 | 13.4 | -0.0 | 13.5 | 13.0 | 15.0 | 15.0 | 0.8 |
| B | 4 | 0.50 | 27 | 13.5 | -0.4 | 13.6 | 14.0 | 15.0 | 15.0 | 1.0 |
| B | 8 | 1.00 | 13 | 13.4 | -0.9 | 13.5 | 13.0 | 14.4 | 15.0 | 0.8 |
| B | 8 | 0.75 | 13 | 13.7 | -0.5 | 13.8 | 14.0 | 15.0 | 15.0 | 1.1 |
| B | 8 | 0.50 | 13 | 13.3 | -0.4 | 13.4 | 13.0 | 15.0 | 15.0 | 1.0 |
| B | 16 | 1.00 | 6 | 12.8 | -0.8 | 12.8 | 13.0 | 14.0 | 14.0 | 1.2 |
| B | 16 | 0.75 | 6 | 13.1 | -0.3 | 13.2 | 13.0 | 14.8 | 15.0 | 1.3 |
| B | 16 | 0.50 | 6 | 13.1 | -1.0 | 13.2 | 13.0 | 14.5 | 15.0 | 1.0 |

### 3.2.2 Effect of travel speed on waypoint navigation

Figure 16 shows the absolute lateral tracking error throughout waypoint navigation, including travel and approach samples. The mean radial acceptance distances show no consistent monotonic relationship with nominal speed across all spacings. The approach speed was identical across nominal speed settings. Each speed-spacing combination comprised one waypoint navigation run per site. The distributions describe the recorded waypoint events within each run. These results characterize the target acceptance behavior of the implemented navigation system.

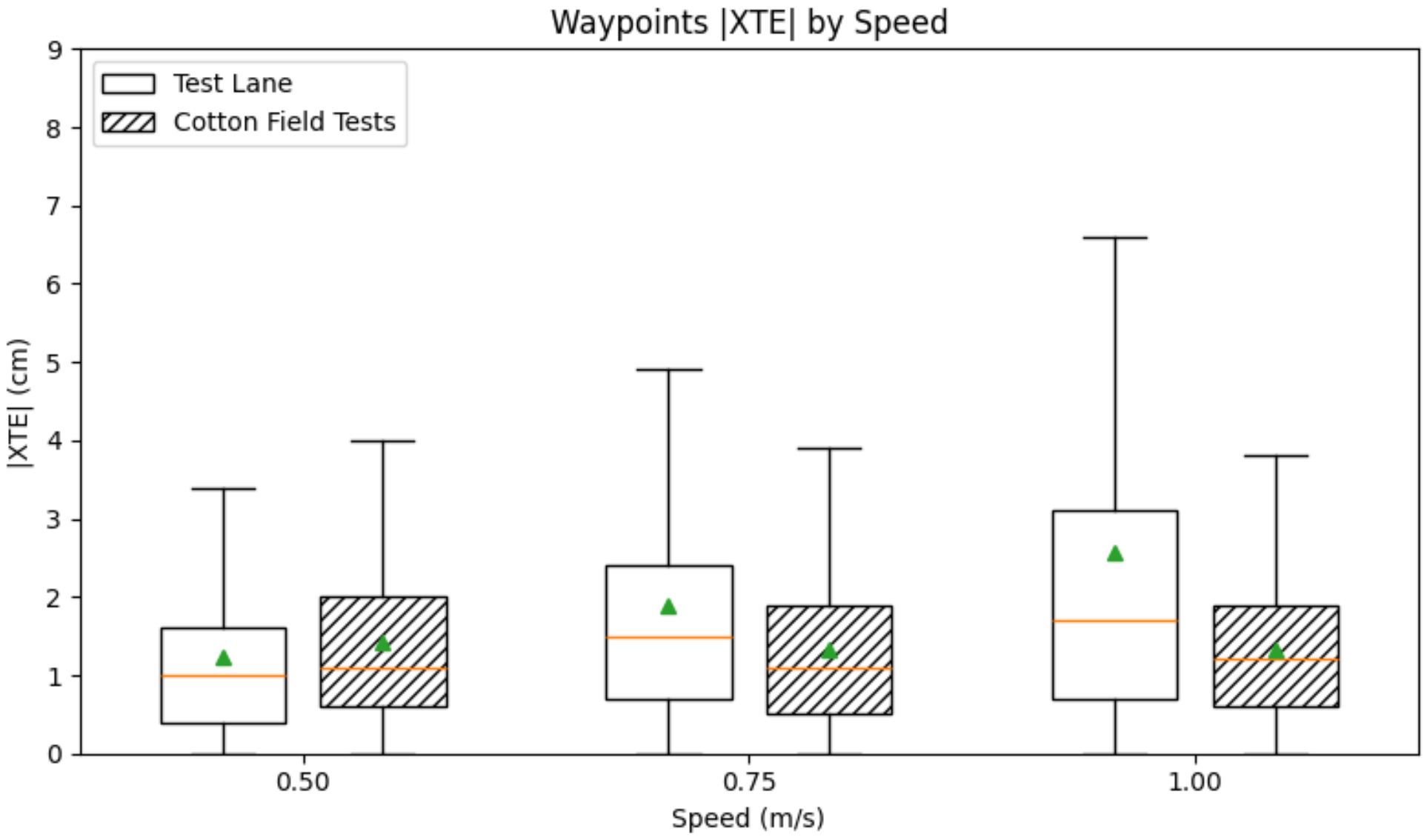

*Figure 16. Distribution of absolute cross-track error during waypoint navigation by commanded travel speed and site. The plot labels Test Lane and Cotton Field Tests refer to Site A and Site B, respectively.*

# 4. Discussion

## 4.1 Straight-line guidance performance at Site A and Site B

The ASABE-based straight-line trials demonstrated centimeter-scale lateral tracking at Site A (gravel road) and Site B (cotton field). Overlapping filtered P95 ranges within each site indicate no consistent increase in the observed errors across the short-term, nominal 1-hour and nominal 24-hour tests (Tables 2–4). The consistently small pooled signed bias at both sites also indicates that the center of the signed XTE distribution remained close to the reference line.

Site B generally exhibited smaller lateral deviations than Site A. The pooled raw P50 values were 1.2 and 1.1 cm at Site A and Site B, respectively, whereas P95 values were 5.5 and 3.5 cm (Table 5). The similar medians and lower P95 and SD at Site B indicate that the sites differed mainly in error variability and upper-range deviations. Satellite geometry, surface conditions and UGV-ground interactions may contribute to these differences. The site comparison describes the tested environments and does not isolate the effect of surface or crop type.

Other agricultural navigation studies provide context for these results. Fue et al. (2020) reported mean absolute tracking errors of 4–9 cm across three straight-row passes using modified Pure Pursuit and multiple sensors. Mwitta and Rains (2024) reported average lateral deviations of 8.3 cm with GPS-based Pure Pursuit and 9.5 cm with integrated GPS and visual guidance. Differences in UGV configuration, sensor inputs, route geometry and error metrics preclude direct performance rankings.

## 4.2 Raw and filtered XTE, speed effects and controller behavior

Filtering reduced the pooled P95 from 5.5 to 5.3 cm at Site A and from 3.5 to 3.2 cm at Site B, while the median signed bias remained unchanged (Table 5). Filtering also reduced the SD of signed XTE. These changes indicate that the LPF attenuated variations in the feedback signal without changing its central signed offset. Because both signals were obtained from the same trajectories, the differences quantify signal conditioning rather than an independent improvement in physical path tracking.

Travel speed affected both lateral and heading-error variability. As the commanded speed increased from 0.50 to 1.00 m/s, the median directional-pair P95 of raw absolute XTE increased from 4.0 to 6.7 cm at Site A and from 3.0 to 4.1 cm at Site B (Table 6). Figure 15 shows the corresponding filtered XTE distributions. The SD of heading error also increased with speed, although filtering reduced this variability across all speed-site combinations. A longer distance traveled between position updates, heading estimation, actuator response and tire-ground interaction may contribute to the speed-associated pattern. Gomez-Gil et al. (2011) observed a similar increase in guidance error with speed in GPS-guided tractor experiments, while Mandow et al. (2007) identified wheel-ground slip as a factor affecting skid-steer UGV motion.

The heading-related RMS angular-command contribution exceeded the XTE-related contribution at every tested speed and at both sites (Table 6). This finding highlights the importance of heading feedback in controlling the UGV orientation while lateral feedback corrects path deviation. The local kinematic analysis in Section 2.3.4 explains the restoring and damping roles of the proportional and derivative terms. Sequential field development and final tuning (Section 2.3.3) supported the selection of derivative feedback, LPF, gains and steering limits. Because the filter coefficients remained constant during final tuning, the tuning results describe the combined effect of the gain and steering-command adjustments. These design choices align with lateral and angular feedback strategies in agricultural steering (Emmi et al., 2024; Gomez-Gil et al., 2011) and the principles of derivative action and feedback filtering (Åström & Murray, 2021).

The paired comparisons (Table 7) yielded median raw-minus-filtered P95 differences of 0.24 cm at Site A and 0.30 cm at Site B. The Wilcoxon signed-rank tests were statistically significant at both sites ($p < 0.05$). The second-minus-first raw P95 differences were positive at both sites, but the paired test was statistically significant only at Site B. This indicates a systematic pass-order difference in the recorded raw error at Site B. The comparison does not establish a travel-direction or site-specific causal effect.

## 4.3 Waypoint acceptance performance

Mean radial waypoint acceptance distances were 13.8 cm at Site A and 13.5 cm at Site B, close to the programmed 15 cm arrival radius (Table 8). Small signed lateral residuals and larger along-track magnitudes indicate that much of the radial distance occurred along the direction of approach to the waypoint. This pattern is consistent with a controller that accepts a target upon entering its specified arrival region. The reported distance characterizes the UGV position at target acceptance, whereas its final settled position can also depend on deceleration, drivetrain response and tire-ground interaction.

Mean radial acceptance distances showed limited variation across the 0.50, 0.75 and 1.00 m/s commanded speeds and the 4, 8 and 16 m waypoint spacings. Radial acceptance distance showed no consistent monotonic relationship with nominal speed. Figure 16 characterizes lateral tracking throughout travel and approach, rather than the radial distance at target acceptance. The two-level speed strategy reduced the commanded speed to a common approach speed of 0.15 m/s near each waypoint, and the same 15 cm arrival radius applied to all configurations. These settings provide a plausible explanation for the similar acceptance distances. Continuous velocity feedback and position measurements after deceleration would help evaluate stopping behavior separately from target acceptance.

## 4.4 Practical implications and scope of evaluation

RTK-GNSS positioning supplied both navigation feedback and the position reference for evaluation. GNSS measurement error can propagate into XTE, trajectory-derived heading and target distance. A common reference-station offset may shift absolute coordinates without substantially altering relative lateral separation. The ZED-F9P nominal horizontal accuracy of 0.01 m + 1 ppm CEP applies under suitable observation conditions (u-blox, 2024), while satellite visibility and geometry, multipath, baseline length and correction availability influence actual accuracy. ArduSimple (2025b) distinguishes relative rover precision from the absolute accuracy of base coordinates. Nguyen and Cho (2023) independently evaluated low-cost ZED-F9P-based devices during agricultural UGV motion, reporting approximately 4 cm dynamic positioning accuracy and guidance RMS XTE below 3 cm in most tested conditions. Janos and Kuras (2021) also demonstrate the importance of observation conditions and antenna configuration. These studies provide context for receiver suitability, whereas the present results quantify reference-relative navigation performance rather than absolute accuracy against an independent survey reference.

The field evaluation addressed straight-line and collinear waypoint guidance under relatively open-sky conditions. GNSS quality indicators such as RTK fix status (solution type), satellite count, position dilution of precision (PDOP, a measure of satellite geometry), and correction age (time since the latest correction) were not recorded in the navigation logs. Independent position and heading references would help separate localization error from tracking error. The formal evaluation characterized the complete fine-tuned controller at the two sites and three commanded speeds.

For the intended application of plastic contaminant retrieval, the over-the-row UGV must navigate to approximately georeferenced target regions and subsequently position the manipulator within reach of the target. The required navigation tolerance depends on aerial target uncertainty, onboard camera field of view, manipulator workspace and final UGV position. Agricultural harvesting research emphasizes the combined importance of localization, manipulator workspace and target accessibility (Bac et al., 2014; Gharakhani et al., 2024). The straight-line tracking and waypoint acceptance results provide an engineering basis for defining these tolerances and developing the subsequent perception and manipulation stages.

# 5. Conclusions and future work

## 5.1 Conclusion

This study developed a modified over-the-row UGV and implemented a single-antenna RTK-GNSS navigation framework for cotton-field operation and future plastic contaminant retrieval. The selected controller combined XTE and trajectory-derived heading feedback with PD control, LPF, steering constraints and waypoint approach logic. The fine-tuned configuration was evaluated through ASABE-based straight-line trials and separate waypoint navigation tests at Site A and Site B.

The short-term, nominal 1-hour and nominal 24-hour straight-line tests demonstrated centimeter-scale reference-relative tracking at both sites. Pooled raw P50 absolute XTE was 1.2 cm at Site A and 1.1 cm at Site B, with corresponding P95 values of 5.5 and 3.5 cm. Site B generally exhibited smaller upper-range errors across the test classifications.

Filtering reduced the pooled P95 to 5.3 cm at Site A and 3.2 cm at Site B. The paired raw-minus-filtered P95 comparisons were statistically significant at both sites. Lateral and heading-error variability increased with commanded travel speed, and heading feedback accounted for the larger RMS angular-command contribution across the tested conditions. These findings characterize the tracking and feedback behavior of the fine-tuned controller.

For waypoint navigation, the overall mean radial acceptance distances were 13.8 cm at Site A and 13.5 cm at Site B, consistent with the programmed 15 cm arrival radius. Acceptance distances remained similar across the tested speeds and spacings with the common low-speed approach settings. Together, the straight-line guidance and waypoint acceptance results establish a navigation baseline for future integration with robotic plastic contaminant detection and retrieval.

## 5.2 Future work

Future straight-line guidance studies should expand the range of field conditions, including soil surfaces, slopes, crop growth stages, row configurations and GNSS observation conditions. Independent position references and GNSS quality logging would support evaluation of absolute positioning accuracy and guidance repeatability under satellite obstruction and multipath. The UGV should also be tested with the complete robotic payload to assess the effects of added mass on steering, wheel slip and energy use.

To improve the controller feedback evaluated in this study, future work should compare the existing trajectory-derived heading estimate with heading measurements from an IMU, a second GNSS antenna or a combined GNSS and inertial navigation system. Such measurements could improve startup, low-speed and turning behavior. Evaluation on curved paths, row-end turns and noncollinear waypoint sequences should assess the resulting performance and guide further controller tuning.

For waypoint navigation, future experiments should examine final settled positioning, deceleration and stopping distance using independent position and velocity measurements. Waypoints should also be generated directly from georeferenced UAV imagery of plastic-contaminated locations rather than only from predefined reference lines. Path optimization could determine an efficient order for visiting these targets, while obstacle detection and avoidance would support autonomous operation around plants, people, equipment and other field objects.

The navigation framework should subsequently be integrated with the robotic arm, depth camera, object localization method and end effector. After the UGV reaches an approximate target location, the onboard camera should verify and localize the plastic item, allowing the robotic arm to grasp the contaminant and place it in a collection container. Evaluation of the complete workflow would establish how navigation accuracy, stopping behavior, arm motion, plant interference and target visibility influence retrieval performance.